\documentclass[letterpaper]{article}

\usepackage{aaai2027}
\usepackage[hyphens]{url}
\usepackage{graphicx}
\usepackage{natbib}
\usepackage{caption}
\usepackage{amsmath,amssymb}
\usepackage{amsthm}
\usepackage{booktabs}
\usepackage{multirow}
\usepackage{xcolor}
\usepackage{tcolorbox}
\tcbuselibrary{breakable}
\usepackage{algorithm}
\usepackage{algorithmic}

\newcommand{\method}{CXPO}
\newcommand{\bench}{FCIP-Bench}
\newtheorem{definition}{Definition}
\newtheorem{proposition}{Proposition}
\theoremstyle{definition}
\newtheorem{assumption}{Assumption}
\theoremstyle{plain}
\newtheorem{corollary}{Corollary}
\newtheorem*{proprestate}{Proposition 1 (Identifiability of visual reliance)}

\newtcolorbox{questionbox}[1][]{breakable,before upper={\interlinepenalty=10000},colback=gray!6,colframe=black!60,
  boxrule=0.5pt,arc=1.5pt,left=6pt,right=6pt,top=4pt,bottom=4pt,#1}
\newtcolorbox{promptbox}[2][]{breakable,colback=gray!6,colframe=black!60,
  boxrule=0.5pt,arc=1.5pt,left=6pt,right=6pt,top=4pt,bottom=4pt,
  title={#2},fonttitle=\bfseries\small,colbacktitle=gray!20,
  coltitle=black,#1}

\newcommand{\cnote}[1]{\emph{(#1)}}
\newtcolorbox{casebox}[1]{colback=white,colframe=black!70,boxrule=0.6pt,
  arc=1.5pt,left=5pt,right=5pt,top=4pt,bottom=4pt,
  title={#1},fonttitle=\bfseries\small,colbacktitle=black!12,
  coltitle=black}

\title{Enhancing Visually Grounded Reasoning Through Counterfactual Cross-View Policy Optimization}

\author{
  Xiao~Chen\textsuperscript{\rm 1}\equalcontrib, Wenhao~Gao\textsuperscript{\rm 1}\equalcontrib,
  Zheng~Yang\textsuperscript{\rm 1}, Caixia~Yuan\textsuperscript{\rm 1},\\
  Fangxiang~Feng\textsuperscript{\rm 1}, Liyun~Wen\textsuperscript{\rm 2},
  Huixing~Jiang\textsuperscript{\rm 2}, Xiaojie~Wang\textsuperscript{\rm 1}\corresponding
}
\affiliations{
  \textsuperscript{\rm 1}Beijing University of Posts and Telecommunications\\
  \textsuperscript{\rm 2}Li Auto Inc.\\
  \{chenxiaooovo, whgao, 2024111088, yuancx, fxfeng, xjwang\}@bupt.edu.cn\\
  \{wenliyun, jianghuixing\}@lixiang.com
}

\begin{document}
\maketitle

\begin{abstract}
Despite the remarkable success of vision--language models (VLMs), they
remain highly susceptible to language priors. In particular, on questions
with strong priors, a binary outcome reward on the final answer alone cannot
effectively distinguish the contribution of language priors from that of
visual evidence. To address this, we introduce an automated, scalable
pipeline that synthesizes photorealistic factual--counterfactual image
pairs with view-specific verified answers, yielding \bench{}. Building on
these paired views, we propose Counterfactual Cross-View Policy
Optimization (\method{}), which integrates vision--prior conflict into
policy optimization at two complementary levels: at the data level, a
balanced mixture of the paired views with view-specific rewards makes
visual reliance reward-identifiable, and at the objective level, an
answer-agnostic cross-view divergence encourages view-sensitive
predictions. Extensive experiments across three VLM backbones demonstrate
that \method{} consistently outperforms baselines on both factual and
counterfactual views, raising counterfactual accuracy by an average of
27.3 points over the base models, and further improves general visually grounded reasoning across external benchmarks.

\end{abstract}

\section{Introduction}

Vision--language models (VLMs) have made rapid progress in jointly perceiving
visual content and reasoning over multimodal inputs~\citep{qwen25vl,mathvista2024}.
Recently, reinforcement learning with verifiable rewards (RLVR)~\citep{deepseekmath2024,deepseekr1} 
has further advanced these capabilities through outcome-based supervision on tasks
with automatically checkable answers~\citep{visionr1,mmeureka2025}. To better ground such reasoning 
in visual evidence, recent studies have explored several complementary strategies, including 
constructing perception-intensive training data~\citep{twin2025}, assigning greater policy-gradient 
credit to tokens that depend on visual inputs~\citep{vppo2026,pgpo2026,vgpo2026}, 
and contrasting predictions under visual perturbations~\citep{papo2025,cfpo2026}.

\begin{center}
  \centering
  \includegraphics[width=0.9\columnwidth]{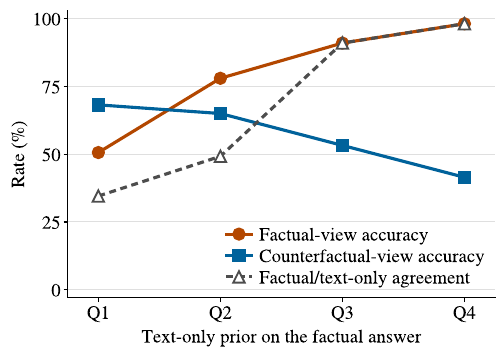}
  \captionof{figure}{The perception--prior reward confound on verified
  factual--counterfactual pairs.}
  \label{fig:gap}
\end{center}

Despite these advances, existing perception-enhanced methods 
largely leave unresolved whether outcome rewards can distinguish reliance on 
visual evidence from reliance on language priors. Reliable visually grounded 
reasoning is contingent upon a correct perceptual premise, 
which must be established from the current visual evidence rather than 
from prior expectations. Consider the question ``How many tails does this cat have?'' 
posed on an edited image in which the cat visibly has three tails. A correct answer requires 
the perceptual premise to be derived from the image itself, by counting the visible tails, 
even though the language prior strongly favors one tail. Under conventional single-view supervision, 
however, such conflicts rarely surface: each question is typically paired with a single visually 
supported answer, which often also aligns with the language prior. The outcome reward therefore
cannot distinguish prior-following from evidence-grounded reasoning, leaving
models little incentive to ground their answers in the visual evidence and
free to favor what is expected over what is shown.

Such prior-following is a systematic pattern rather than an occasional
slip. We sort the verified factual--counterfactual pairs in the test split of our benchmark
by the text-only probability that Qwen2.5-VL-7B~\citep{qwen25vl}
assigns to the factual answer, namely its own prior support for that
answer, and split them into quartiles from the lowest support (Q1) to the
highest (Q4). Figure~\ref{fig:gap} reports per-quartile accuracy under
each view, together with the rate at which factual-view answers agree
with text-only answers. Although every factual answer is verified against
its image, factual-view accuracy rises steadily with prior support, and
the answers produced with the image increasingly agree with those
produced without it, becoming nearly indistinguishable from the third
quartile onward. Under the factual view, therefore, the outcome reward alone
cannot separate the contribution of visual evidence from that of the
language prior. In contrast, accuracy under the counterfactual view 
declines monotonically as the same prior strengthens against its verified 
answer: correctness there cannot be inherited from the prior and must come 
from reading the image, which makes the need for visual evidence explicit. 
Two additional VLMs, DeepEyes-7B~\citep{deepeyes} and
Thyme-RL-7B~\citep{thyme}, probed in the same way against their own
text-only priors, exhibit the same pattern
(Appendix~\ref{app:exp}).
Consequently, single-view outcome
supervision rewards prior-following whenever the prior happens to agree
with the verified answer, without requiring the policy to use the image.
We term this failure the \emph{perception--prior reward confound}. It
motivates paired supervision that associates the same question with two
views carrying different verified answers, making visual reliance
identifiable from the outcome reward itself.

Building upon these observations, we first construct \bench{} through an 
automated, scalable pipeline that synthesizes photorealistic factual--counterfactual 
image pairs. On this data foundation, we propose \method{}, a policy optimization framework 
driven by vision--prior conflict. \method{} draws rollouts from a balanced mixture of the paired views, 
scores each view against its own verified answer, and augments the objective with an answer-agnostic 
cross-view divergence between the policy's predictions under the two views. The two mechanisms play 
complementary roles: mixed-view outcome supervision supplies semantic direction and makes visual 
reliance reward-identifiable, while the cross-view divergence encourages view-sensitive predictions 
through a dense token-level signal that remains available as outcome reward saturation increasingly
produces uniform-reward groups with zero group-relative advantages. The divergence requires neither an additional reward model nor external annotation, 
as it is computed from the policy's paired-view conditionals along sampled rollouts. 

In summary, our contributions are as follows:

\begin{itemize}
  \item We develop an automated, scalable pipeline that
  synthesizes photorealistic factual--counterfactual image pairs with view-specific verified answers, yielding \bench{}, where the verified answer under
  each counterfactual view contradicts the commonsense expectation.
  \item We propose \method{}, which integrates vision--prior conflict into 
  policy optimization at two complementary levels: at the data level, mixed-view outcome 
  supervision renders visual reliance reward-identifiable, and at the objective level, an
  answer-agnostic cross-view perceptual divergence encourages view-sensitive predictions 
  that the view-specific reward steers toward the verified answer.
  \item Extensive experiments across three VLM backbones demonstrate that
  \method{} outperforms baselines on both views of \bench{},
  raising counterfactual accuracy by an average of 27.3 points over the
  base models while enhancing broader visually grounded reasoning.
\end{itemize}

\section{Related Work}

\subsection{Counterfactual Data and Benchmarks}
Counterfactual data and benchmarks probe or reduce reliance on
language priors by exposing or disrupting the shortcut from a question to its
most likely answer. Training-oriented methods construct counterfactual
samples or pairs for learning: following the changing-priors diagnosis of VQA-CP~\citep{vqacp2018},
CSS~\citep{chen2020css} masks critical objects or question words and
reassigns the target answer, while CounterCurate~\citep{countercurate2024}
and CF-VLM~\citep{cfvlm2025} construct generated or minimally edited
counterfactual image--text pairs for contrastive or generative
fine-tuning. Complementarily, evaluation-oriented benchmarks diagnose
failures in fixed models: WHOOPS!~\citep{whoops2023} and the
counter-commonsense subset of PhD~\citep{phd2025} present single scenes
that contradict prior expectations, and POPE~\citep{pope2023},
HallusionBench~\citep{hallusionbench2024}, and
VLind-Bench~\citep{vlindbench2025} further expose prior reliance and
object hallucination. Overall, these works supply counterfactual training
resources and diagnostic benchmarks. When counterfactual signals enter
learning, they do so through supervised or contrastive objectives
decoupled from outcome rewards, and therefore do not make visual reliance
reward-identifiable under verifiable policy optimization.

\subsection{Perception-Enhanced Policy Optimization}
Credit-reallocation strategies such as VPPO, PGPO, and
VGPO~\citep{vppo2026,pgpo2026,vgpo2026} reweight policy-gradient
updates toward visually dependent tokens and trajectories while leaving the outcome reward itself
unchanged. Auxiliary-condition training instead derives a
degraded condition from the presented input and incorporates it into
optimization. Closest to our work is PAPO~\citep{papo2025}, which
augments GRPO with an implicit perception loss: it masks a large
fraction of the patches of the presented image and maximizes the
token-level divergence between the intact and masked conditionals. In
the same family, CFPO~\citep{cfpo2026} degrades internal
representations by suppressing critical visual values,
NoisyRollout~\citep{noisyrollout2025} mixes rollouts from clean and
Gaussian-distorted views, and DeFacto~\citep{defacto2026} assigns an
abstention target after removing question-critical evidence.
Under these auxiliary or evidence-removal conditions, the task target is
either preserved or replaced with abstention, so no altered condition
corresponds to a different verified semantic answer. We instead
study supervision on paired, intact, and answerable views whose
verified semantic answers differ.

\section{\bench{}}
\label{sec:bench}

\begin{figure*}[t]
  \centering
  \includegraphics[width=0.85\textwidth]{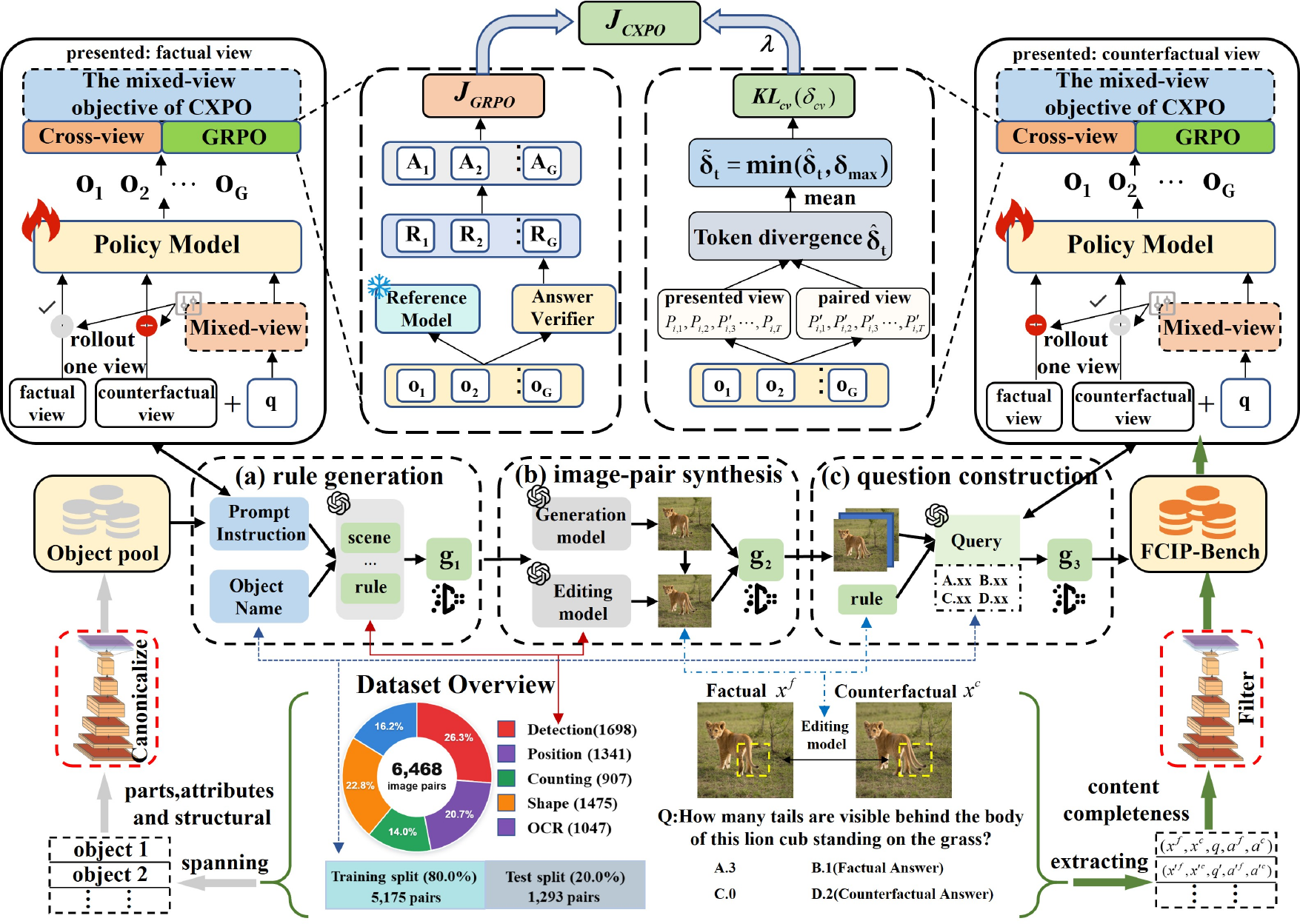}
  \caption{Overview of the \bench{} construction pipeline and the \method{}
  framework.}
  \label{fig:framework}
\end{figure*}

Motivated by the perception--prior reward confound established above, we
build \bench{} through an automated, scalable synthesis pipeline. Formally, each factual--counterfactual pair is a tuple
$(x^f,x^c,q,O,a^f,a^c)$, where $x^f$ is a synthetic factual view and
$x^c$ is obtained from $x^f$ by a localized counterfactual edit that
alters a single commonsense factor of the scene while leaving the rest
unchanged. The two views share the same question $q$ and four-option
set $O$, and $a^f,a^c\in O$ are the verified answers under the factual
and counterfactual views, respectively, with $a^f\neq a^c$.

\subsection{Construction Pipeline}
\label{sec:pipeline}

As illustrated in the middle part of Figure~\ref{fig:framework}, the
pipeline constructs each pair in three stages, and each stage ends
with an automatic model-based gate that filters candidates before the
next stage. Appendix~\ref{app:pipeline} provides per-stage
prompts, model configurations, and the acceptance criteria of the three
gates.

\paragraph{Stage 1: Counterfactual rule generation.}
We assemble an object pool from standard detection and segmentation
resources, canonicalizing object names and removing duplicates. For each
object, a language model identifies commonsense regularities over its
distinctive parts, attributes, and structure, and proposes counterfactual
rules, each specifying a local, fine-grained, and renderable edit that
explicitly violates one such regularity and paired with a factual prompt
describing the unedited scene. A separate text-only critic then serves as
the rule-validity gate, filtering out rules that describe plausible
design variants, require expert knowledge to adjudicate, or are too
vague to depict.

\paragraph{Stage 2: Image-pair synthesis.}
Given a verified rule $r$ and its factual prompt $p$ from Stage~1, an
image-generation model first produces the photorealistic factual image
$x^{f}$ from $p$, and an image-editing model then applies $r$ to $x^{f}$
to obtain the counterfactual image $x^{c}$. The edit-fidelity gate
examines each synthesized pair with a multimodal verifier, retaining it
only when the intended edit is present in $x^{c}$, absent from $x^{f}$,
and localized to the target region.

\paragraph{Stage 3: Visual question construction.}
For each verified pair, we prompt a multimodal model, conditioned on the
counterfactual image and the Stage-1 rule, to produce a question stem and
four options: the counterfactual answer $a^{c}$ visually supported by the
edited view, the factual answer $a^{f}$ reflecting the conventional
attribute, and two distractors of the same attribute type. By
construction, the question isolates the intervened factor, so it remains
answerable under both views, with the presented view determining which
option is correct. The answer-uniqueness gate then verifies that $a^{f}$
and $a^{c}$ are each correct under their respective view and that no two
options are semantically equivalent. We permute the answer letters
independently for each pair, keeping the marginal answer distribution
approximately uniform to mitigate position bias and guessing shortcuts.

\subsection{Dataset Overview}
\label{sec:overview}

Each pair in \bench{} yields two items that share the same question and four
options: a factual item $(x^{f}, q, a^{f})$ and a counterfactual item
$(x^{c}, q, a^{c})$. After the
three gates filter the candidate pairs, \bench{} comprises $6{,}468$
factual--counterfactual pairs spanning $3{,}008$ distinct objects. We
hold out $1{,}293$ pairs as the test split, which serves as the
evaluation benchmark throughout this paper, and use the remaining
$5{,}175$ pairs for training (split details in
Appendix~\ref{app:exp}).

To characterize how VLM perception varies with the type of visual evidence a
question targets, we group the pairs into five categories: Detection (presence of a salient object or
part), Shape (geometric form and proportion), Position (spatial
arrangement and relative location), OCR (rendered text or characters),
and Counting (number of target instances). The lower part of
Figure~\ref{fig:framework} reports the per-category composition.

\section{Method}
\label{sec:method}

\subsection{Preliminaries and Problem Formalization}
\label{sec:prelim}

\paragraph{Group relative policy optimization.}
We consider a training example $(x, q, a)$ comprising an image $x$, a textual query
$q$, and a verified answer $a$. GRPO~\citep{deepseekmath2024} samples a group of $G$ responses
$\{o_i\}_{i=1}^{G}$ from $\pi_{\theta_{\mathrm{old}}}$ given $(x, q)$,
and assigns to each a binary reward $r_i = r(o_i, a)\in\{0,1\}$ based
solely on whether its final answer matches $a$. The advantage of $o_i$
is its group-normalized reward,
\begin{equation}
\hat{A}_i = \frac{r_i - \mathrm{mean}(\{r_j\}_{j=1}^{G})}
                 {\mathrm{std}(\{r_j\}_{j=1}^{G})},
\label{eq:grpo-adv}
\end{equation}
with the convention that a group of coinciding rewards receives zero
advantages. The policy $\pi_\theta$ is then updated by maximizing a
clipped surrogate objective, in which this single trajectory-level
advantage is broadcast to every timestep:
\begin{equation}
\begin{aligned}
\mathcal{J}_{\mathrm{GRPO}}(\theta;\mathcal{D}) = {} &
\mathbb{E}_{(x,q,a)\sim\mathcal{D},\,\{o_i\}\sim\pi_{\theta_{\mathrm{old}}}}
\bigg[ \frac{1}{G}\sum_{i=1}^{G}\frac{1}{|o_i|}\sum_{t=1}^{|o_i|} \Big( \\
& \min\!\big( \rho_{i,t}\hat{A}_i,\
\mathrm{clip}(\rho_{i,t}, 1{-}\epsilon, 1{+}\epsilon)\hat{A}_i \big) \\
& \qquad - \beta\, D_{\mathrm{KL}}[\pi_\theta \,\|\, \pi_{\mathrm{ref}}] \Big) \bigg],
\end{aligned}
\label{eq:grpo}
\end{equation}
where $\rho_{i,t} = \pi_\theta(o_{i,t}\mid x, q,
o_{i,<t})\,/\,\pi_{\theta_{\mathrm{old}}}(o_{i,t}\mid x, q, o_{i,<t})$
is the token-level probability ratio, $\epsilon$ is the clip range, and
the KL term with coefficient $\beta$ penalizes deviation from the
reference policy $\pi_{\mathrm{ref}}$. This
outcome-based verification exhibits a two-tiered limitation. At the
reward level, it scores an answer without reference to the evidence
that produced it, and thus cannot distinguish a response grounded in
the presented image from one that reaches the same answer through the
language prior. At the group level, the binary reward shapes the
update only through within-group differences, so a group whose
rollouts all receive the same reward contributes no reward-derived
learning signal, a condition that becomes increasingly common as the
outcome reward saturates.

\paragraph{The perception--prior reward confound.}
We formalize the reward-level limitation. Let $\Pi_{0}$ denote the
class of \emph{image-blind} policies, whose output distribution
depends on the query alone, as exemplified by the text-only policy
that isolates the language prior. Writing $R(\pi;\mathcal{D}) =
\mathbb{E}_{(x,q,a)\sim\mathcal{D},\,o\sim\pi(\cdot\mid x,q)}
[\,r(o,a)\,]$ for the expected reward of a policy $\pi$, the
additional return available from using the image is the
\emph{identifiability gap}
\begin{equation}
\Gamma(\mathcal{D}) = \max_{\pi} R(\pi;\mathcal{D})
- \max_{\pi\in\Pi_{0}} R(\pi;\mathcal{D}) \;\ge\; 0,
\label{eq:idgap}
\end{equation}
and visual reliance is reward-identifiable on $\mathcal{D}$ only when
$\Gamma(\mathcal{D})>0$. Single-view supervision fails this
condition. Whenever each query in the support of $\mathcal{D}$
co-occurs with a single verified label, $\Pi_{0}$ contains a policy
that memorizes the query-to-label mapping and attains the
unconstrained optimum, so $\Gamma(\mathcal{D})=0$. Moreover,
prior-consistent items dominate this regime~\citep{vqacp2018}, where
the text-only policy already ranks the verified answer first, so the
image-blind optimum is reached by sharpening the prior rather than
reading the image. This is the formal counterpart of the confound
identified in Figure~\ref{fig:gap}.

\subsection{Overview of \method{}}
\label{sec:method-overview}
As illustrated in the upper part of Figure~\ref{fig:framework},
\method{} therefore equips each question with the two views of an
\bench{} pair, a factual view and a counterfactual view whose
verified answers differ, with the counterfactual answer standing in
explicit conflict with the language prior. Under this pairing, an
image-blind policy returns the same answer distribution regardless of
the view and can answer correctly on at most one view, whereas a
policy that reads the presented view can answer both. Building on
GRPO, \method{} introduces two complementary mechanisms: (1)
\emph{mixed-view outcome supervision}, which makes visual reliance
identifiable from the outcome reward itself, and (2) a
\emph{cross-view perceptual divergence}, which still supplies a dense
learning signal when the outcome reward saturates.

\subsection{Mixed-view Outcome Supervision}
\label{sec:reward}
We now address the reward-level limitation. Let $\mathcal{D}_{f}$ and
$\mathcal{D}_{c}$ denote the distributions over the factual and
counterfactual items of the \bench{} pairs. Rather than training on
either alone, we draw each presented view from their mixture, which
retains both views of every pair, the counterfactual with weight $w$
and the factual with the remaining weight:
\begin{equation}
\mathcal{D}_{w} = (1-w)\,\mathcal{D}_{f} + w\,\mathcal{D}_{c},
\qquad w\in(0,1).
\label{eq:mixture}
\end{equation}
Under $\mathcal{D}_{w}$, rollouts are sampled conditional on the
presented view $v\in\{f,c\}$ and scored by the standard verifiable
reward $r(o, a^{v})$ against the answer verified for that view. Each
rollout group is generated under a single presented view, so the
advantage of Eq.~\eqref{eq:grpo-adv} is estimated within one view. This
supervision requires no reward model and leaves Eq.~\eqref{eq:grpo}
untouched, replacing only its distribution argument $\mathcal{D}$ by
$\mathcal{D}_{w}$.

\begin{proposition}[Identifiability of visual reliance]
\label{prop:ident}
Let $r(o, a^{v})$ be the binary reward that equals $1$ if the final
answer of $o$ matches $a^{v}$ and $0$ otherwise. Assume that the two
views of every pair share the same query with $a^{f}\neq a^{c}$, that
each query appears in a single pair, and that a policy answering each
presented view correctly is realizable. Then the identifiability gap of
Eq.~\eqref{eq:idgap} satisfies
\begin{equation}
\Gamma(\mathcal{D}_{w}) \;=\; \min(w,\,1{-}w) \;>\; 0,
\label{eq:gammabound}
\end{equation}
and is uniquely maximized at the balanced mixture $w=\tfrac{1}{2}$. By
contrast, $\Gamma=0$ under the single-view restriction of the same
pairs, and remains $0$ when its presented images are further perturbed
in any answer-preserving way (proof in Appendix~\ref{app:proof}).
\end{proposition}

The assumption that each query appears in a single pair holds by
construction in \bench{}, where every pair carries a distinct question.
The margin admits a direct interpretation: an image-blind policy
collects the reward on at most the larger view fraction
$\max(w,1{-}w)$, so the remaining $\min(w,1{-}w)$ accrues only to
policies that read the presented view and is largest at the balanced
mixture.
Reshaping the training distribution therefore reshapes the set of
reward-optimal policies without modifying the reward itself, ensuring
that the policy is rewarded not merely for producing a verified
answer, but for producing the answer verified under the view it was
shown.

\subsection{Cross-view Perceptual Divergence}
\label{sec:div}

The mixed-view supervision nonetheless leaves the group-level
limitation untouched: its learning signal
remains confined to the final-answer reward, shapes the update only
through within-group differences, and thus still vanishes on
uniform-reward groups. We therefore introduce a \emph{cross-view
perceptual divergence} that supplies a dense token-level signal
independent of within-group reward variance. It measures the
per-token separation between the policy's predictions under the
presented view and under its paired view, evaluated on the shared
sampled prefix so that each term isolates the effect of the view at a
single decision point.

\begin{definition}[Cross-view perceptual divergence]
\label{def:div}
For a pair with views $x^{f},x^{c}$ and shared question $q$, and a
response $o$ sampled under view $v\in\{f,c\}$ with paired view $\bar{v}$, write
$\pi^{u}_{t} = \pi_\theta(\cdot\mid x^{u}, q, o_{<t})$ for
$u\in\{f,c\}$. Then
\begin{equation}
\delta(o; x^{v}, x^{\bar{v}}) = \frac{1}{|o|}\sum_{t=1}^{|o|}
D_{\mathrm{KL}}\big( \pi^{v}_{t} \,\big\|\, \pi^{\bar{v}}_{t} \big).
\label{eq:div}
\end{equation}
\end{definition}

The divergence vanishes identically on the image-blind set $\Pi_{0}$ and grows as the token-level predictions shift
when the paired view is substituted, so \method{} maximizes it for
every sampled response. Because every response token contributes a
term, this signal is available at each update whether or not the
rollout group carries reward variance. The orientation of the
divergence follows the presented view, so the mixed-view supervision
covers both orientations of each pair.

The divergence is answer-agnostic, referencing neither $a^{v}$ nor the
correctness of $o$, so many of its maximizers separate the two
view-conditioned distributions without moving either toward a verified
answer. It therefore enters the objective as a small auxiliary term
whose direction is anchored by the view-specific
reward. Unlike a corrupted copy of the presented
image~\citep{papo2025}, the paired view
carries a different verified answer, so the separation that $\delta$
encourages aligns with an answer change that the reward supervises. In practice, we estimate $\delta$ with the
non-negative low-variance estimator of~\citet{schulman2020kl}.
That conditional is held fixed at $\pi_{\theta_{\mathrm{old}}}$ during
the update, computed in a single extra forward pass, so gradients flow
only through the presented view.

\subsection{The \method{} Objective}
\label{sec:obj}

Integrating the two mechanisms yields the final objective:
\begin{equation}
\mathcal{J}_{\mathrm{CXPO}}(\theta) =
\mathcal{J}_{\mathrm{GRPO}}(\theta;\mathcal{D}_{w})
+ \lambda\, \mathbb{E}_{\mathcal{D}_{w},\,\pi_{\theta_{\mathrm{old}}}}
\big[ \delta(o; x^{v}, x^{\bar{v}}) \big],
\label{eq:cxpo}
\end{equation}
where the expectation draws the presented item $(x^{v},q,a^{v})$ from
$\mathcal{D}_{w}$ and $o$ from
$\pi_{\theta_{\mathrm{old}}}(\cdot\mid x^{v},q)$, and $\lambda$ weights
the perceptual term. The paired view $x^{\bar{v}}$ is uniquely
determined by the presented item, because each query belongs to a
single pair. Together, the two terms address the two-tiered
limitation: the mixture removes image-blind
policies from the reward-optimal set, and the divergence supplies a
signal that survives when the within-group reward variance vanishes.

\section{Experiments}
\label{sec:experiments}

\subsection{Experimental Settings}
\label{sec:exp-setup}

\paragraph{Models, data, and baselines.}
We apply \method{} to Qwen2.5-VL-3B, Qwen2.5-VL-7B~\citep{qwen25vl}, and
Qwen3-VL-8B~\citep{qwen3vl,qwen3} and train on the \bench{} training split of $5{,}175$
verified pairs, holding out $1{,}293$ pairs for evaluation. We benchmark
at two levels. To characterize the difficulty of \bench{}, we evaluate a
broad suite of frontier VLMs, spanning non-reasoning models
(GPT-4.1 and the Qwen2.5-VL family from 3B to 72B~\citep{qwen25vl}) and
reasoning models (GPT-5.5, GPT-5.1, o4-mini, Thyme-RL~\citep{thyme},
MiMo-VL-RL2508~\citep{mimovl2025}, DeepEyes~\citep{deepeyes}). To assess \method{} as a training
method, we compare it against the untrained base model and against
GRPO and PAPO trained on the
same balanced mixed-view data with the same outcome reward and rollout
budget as \method{}.

\paragraph{Training details.}
All three backbones share a single hyperparameter setting to ensure a
fair comparison, with a group size of $G=5$, a rollout batch of $256$
prompts, a learning rate of $1\times10^{-6}$, and a maximum response
length of $2{,}048$ tokens. Every pair contributes both of its views, so
the $200$ optimization steps of each run correspond to five epochs at
the balanced mixture. For the hyperparameters specific to \method{}, we set the mixture
weight to $w=\tfrac{1}{2}$ and the divergence weight to $\lambda=0.02$
by default. Further details are described in
Appendix~\ref{app:exp}.

\paragraph{Evaluation protocol.}
On the held-out \bench{} split we report accuracy separately under the
factual and the counterfactual view. To test out-of-distribution
generalization, we further evaluate on fourteen external benchmarks in
three groups: (1) \textit{multimodal mathematical reasoning}, with
Geo3k, MathVista, We-Math, MMK12, and MathVerse, (2)
\textit{vision-dependent multimodal reasoning}, with LogicVista,
SuperCLEVR Counting, MMMU-Pro, and MathVerse$_{V}$, and (3)
\textit{general multimodal reasoning}, with A-OKVQA, MMStar, MMBench,
POPE, and CVBench. We report accuracy averaged over eight samples per query (avg@8)
at an inference temperature of $1.0$, scoring the boxed answer by exact match and
eliminating reliance on LLM-as-a-judge. Unless otherwise specified, all
quantitative analyses are conducted on Qwen2.5-VL-7B.

\begin{table}[t]
\centering
\small
\setlength{\tabcolsep}{1mm}
\begin{tabular}{@{}lcccccc@{}}
\toprule
\textbf{Model}
& \textbf{Count.} & \textbf{Dete.} & \textbf{OCR}
& \textbf{Pos.} & \textbf{Shape} & \textbf{Avg.} \\
\midrule
\multicolumn{7}{l}{\textit{Non-Reasoning Models}} \\
GPT-4.1
& \textbf{52.78} & \textbf{68.82} & \textbf{85.71} & \textbf{53.36} & \textbf{67.80} & \textbf{65.89} \\
Qwen2.5-VL-3B
& 37.50 & 35.74 & 69.64 & 26.26 & 36.69 & 39.74 \\
Qwen2.5-VL-7B
& 36.60 & 45.48 & 75.24 & 31.90 & 41.53 & 45.36 \\
Qwen2.5-VL-32B
& 46.49 & 55.78 & \underline{82.46} & 37.50 & 44.61 & 51.04 \\
Qwen2.5-VL-72B
& \underline{50.29} & \underline{56.44} & 78.07 & \underline{44.44} & \underline{50.00} & \underline{53.97} \\
\midrule
\multicolumn{7}{l}{\textit{Reasoning Models}} \\
GPT-5.5
& \underline{65.00} & \textbf{68.53} & \textbf{95.24} & \textbf{64.93} & \underline{63.39} & \textbf{70.46} \\
GPT-5.1
& \textbf{66.67} & 59.71 & 83.33 & \underline{55.60} & 57.29 & 63.11 \\
o4-mini
& 57.22 & \underline{64.71} & \underline{89.52} & 47.39 & \textbf{63.73} & \underline{63.88} \\
Thyme-RL
& 39.17 & 43.86 & 78.81 & 33.35 & 44.28 & 46.80 \\
MiMo-VL-RL2508
& 38.19 & 49.08 & 78.75 & 37.50 & 44.45 & 48.93 \\
DeepEyes
& 39.79 & 42.79 & 79.23 & 32.74 & 41.82 & 45.99 \\
\bottomrule
\end{tabular}
\caption{Accuracy of frontier VLMs on the counterfactual view of the
\bench{} test split. Avg.\ is the category-weighted average of the five per-category
accuracies. Best and second-best per block in bold and underlined.}
\label{tab:sota}
\end{table}

\subsection{Main Results}
\label{sec:exp-main}

\paragraph{Persistent difficulty of \bench{} for frontier VLMs.}
As shown in Table~\ref{tab:sota}, \bench{} resists the entire field of
frontier VLMs. Even the strongest model, GPT-5.5, reaches only $70.46$
on the counterfactual view, and the errors across models fall
disproportionately on the prior-consistent answer
(Appendix~\ref{app:exp}). Neither scale
nor test-time reasoning offers
reliable relief. Scaling within the Qwen2.5-VL family leaves even the
largest model far behind the proprietary frontier, open-source
reasoning models barely depart from comparable non-reasoning
backbones, and among the proprietary reasoning models only GPT-5.5
surpasses GPT-4.1. These results indicate that the conflict probed by
\bench{} calls for a targeted training intervention rather than scale
or additional test-time computation.

\begin{table}[t]
\centering
\small
\setlength{\tabcolsep}{1mm}
\begin{tabular}{llccc}
\toprule
\textbf{Model} & \textbf{Method} & \textbf{Factual} & \textbf{Counterfactual} & \textbf{Avg.} \\
\midrule
\multirow{4}{*}{Qwen2.5-VL-3B}
& Base & 54.83 & 39.74 & 47.29 \\
& GRPO & 76.13 & 67.95 & 72.04 \\
& PAPO & 76.21 & 69.46 & 72.84 \\
& \method{} & \textbf{77.78} & \textbf{70.00} & \textbf{73.89} \\
\midrule
\multirow{4}{*}{Qwen2.5-VL-7B}
& Base & 74.64 & 45.36 & 60.00 \\
& GRPO & 79.92 & 72.36 & 76.14 \\
& PAPO & 80.81 & 73.00 & 76.91 \\
& \method{} & \textbf{81.25} & \textbf{74.75} & \textbf{78.00} \\
\midrule
\multirow{4}{*}{Qwen3-VL-8B}
& Base & 80.19 & 48.77 & 64.48 \\
& GRPO & 84.03 & 68.99 & 76.51 \\
& PAPO & 83.95 & 69.38 & 76.67 \\
& \method{} & \textbf{85.70} & \textbf{71.07} & \textbf{78.39} \\
\bottomrule
\end{tabular}
\caption{Main results on the \bench{} test split.}
\label{tab:main}
\end{table}

\paragraph{Main results on \bench{}.}
Table~\ref{tab:main} shows that \method{} provides exactly this
intervention, consistently outperforming all trained baselines on both
views across every backbone. In the 7B class, our model reaches an
average accuracy of $78.00$, ahead of the next-best method PAPO, and
raises the counterfactual accuracy of the base model by $29.39$
points. This
advantage transfers directly to the 3B and Qwen3-VL-8B classes, where
the margin over GRPO remains nearly invariant, demonstrating that the
mechanism generalizes across model scales and generations rather than
exploiting the idiosyncrasies of a single backbone.

\begin{table}[t]
\centering
\small
\setlength{\tabcolsep}{1mm}
\begin{tabular}{@{}lccccc@{}}
\toprule
\textbf{Group} & \textbf{Base} & \textbf{GRPO} & \textbf{PAPO} & \method{} & $\Delta$ \\
\midrule
Mathematical & 45.80 & 51.96 & 54.69 & \textbf{55.56} & +9.76 (+3.60) \\
Vision-dep. & 41.66 & 48.24 & 51.67 & \textbf{52.56} & +10.90 (+4.32) \\
General & 77.28 & 79.35 & 79.84 & \textbf{80.12} & +2.84 (+0.77) \\
\midrule
\textbf{Overall} & 55.86 & 60.68 & 62.81 & \textbf{63.48} & +7.62 (+2.80) \\
\bottomrule
\end{tabular}
\caption{Group averages over the fourteen external benchmarks
(Qwen2.5-VL-7B). Overall is the unweighted mean over the fourteen
benchmarks. $\Delta$ reports \method{}$-$Base, with \method{}$-$GRPO in
parentheses.}
\label{tab:general}
\end{table}

\begin{figure}[t]
  \centering
  \includegraphics[width=\linewidth]{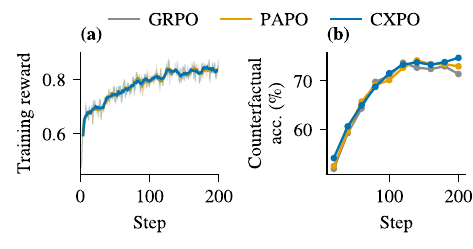}
  \caption{Training dynamics on Qwen2.5-VL-7B. (a) Training reward of
  GRPO, PAPO, and \method{} ($\lambda=0.02$), shown with a moving
  average over seven steps. (b) Counterfactual accuracy on the \bench{}
  test split.}
  \label{fig:dynamics}
\end{figure}

\paragraph{Stable optimization under reward saturation.}
We further analyze training stability in
Figure~\ref{fig:dynamics}. While all three methods fit the outcome
reward along nearly identical trajectories, GRPO and PAPO peak
mid-training and regress thereafter, whereas \method{} improves steadily and attains its best counterfactual accuracy at the final
step. Unlike the baselines, whose learning signal is progressively
emptied by reward saturation, \method{} uses an answer-agnostic
divergence that remains informative throughout, establishing a robust
optimization path consistent with our analysis of the cross-view
perceptual divergence.

\paragraph{Generalization to external benchmarks.}
Finally, as shown in Table~\ref{tab:general}, the gains extend well beyond the paired distribution.
\method{} attains the best result on twelve of the fourteen external
benchmarks, with the largest margin on the
vision-dependent group and the smallest on general multimodal
reasoning. This pattern confirms that conflict-focused training
sharpens visual grounding without eroding general capability. Per-benchmark
results are given in Appendix~\ref{app:exp}.

\subsection{Quantitative Analysis}
\label{sec:exp-analysis}

\paragraph{Ablation study on the two levels of \method{}.}
We analyze the effectiveness of the balanced
mixture and the cross-view divergence. As shown in
Table~\ref{tab:arms}, single-view training attains the highest factual
accuracy yet leaves most of the counterfactual collapse in place,
which is the perception--prior reward confound in its purest form.
That factual advantage is inflated by answers the prior already
supports, so the gap to \method{} on this view measures the removal of
the shortcut rather than a loss of capability. The mixture provides
the largest single contribution, while the divergence adds a
consistent further gain that shrinks in the single-view
setting, where the reward cannot convert the induced view sensitivity
into correct answer flips. The combination of both mechanisms achieves
the best counterfactual and average accuracy, confirming the intended
division of labor between the two levels.

\begin{table}[!t]
\centering
\small
\setlength{\tabcolsep}{1mm}
\begin{tabular}{@{}lccc@{}}
\toprule
\textbf{Configuration} & \textbf{Factual} & \textbf{Counterfactual} & \textbf{Avg.} \\
\midrule
Base model & 74.64 & 45.36 & 60.00 \\
\midrule
Single-view GRPO & 86.19 & 50.12 & 68.16 \\
\quad + $\delta$ only & 86.79 & 51.62 & 69.21 \\
\quad + Mixture only & 79.92 & 72.36 & 76.14 \\
\method{} (Mixture + $\delta$) & 81.25 & \textbf{74.75} & \textbf{78.00} \\
\bottomrule
\end{tabular}
\caption{Ablation of the two levels of \method{}.}
\label{tab:arms}
\end{table}

\begin{table}[!t]
\centering
\small
\setlength{\tabcolsep}{1mm}
\begin{tabular}{lccc}
\toprule
\textbf{Method} & \textbf{Factual} & \textbf{Counterfactual} & \textbf{Avg.} \\
\midrule
GRPO & 79.92 & 72.36 & 76.14 \\
\method{} ($\lambda=0.005$) & 80.80 & \textbf{74.81} & 77.81 \\
\method{} ($\lambda=0.01$)  & 80.52 & 74.48 & 77.50 \\
\method{} ($\lambda=0.02$)  & \textbf{81.25} & 74.75 & \textbf{78.00} \\
\method{} ($\lambda=0.04$)  & 69.93 & 64.33 & 67.13 \\
\bottomrule
\end{tabular}
\caption{Sensitivity to the divergence weight $\lambda$.}
\label{tab:lambda}
\end{table}

\begin{table}[!t]
\centering
\small
\setlength{\tabcolsep}{1mm}
\begin{tabular}{lccc}
\toprule
\textbf{Divergence target} & \textbf{Factual} & \textbf{Counterfactual} & \textbf{Avg.} \\
\midrule
\multicolumn{4}{l}{\textit{Qwen2.5-VL-7B}} \\
Base model & 74.64 & 45.36 & 60.00 \\
Masked presented (PAPO) & \underline{80.81} & 73.00 & \underline{76.91} \\
Masked paired view & 76.87 & \textbf{76.10} & 76.49 \\
Intact paired view (\method{}) & \textbf{81.25} & \underline{74.75} & \textbf{78.00} \\
\midrule
\multicolumn{4}{l}{\textit{Qwen3-VL-8B}} \\
Base model & 80.19 & 48.77 & 64.48 \\
Masked presented (PAPO) & 83.95 & 69.38 & 76.67 \\
Masked paired view & \underline{84.99} & \underline{70.45} & \underline{77.72} \\
Intact paired view (\method{}) & \textbf{85.70} & \textbf{71.07} & \textbf{78.39} \\
\bottomrule
\end{tabular}
\caption{Intervention versus corruption on \bench{}.}
\label{tab:mask}
\end{table}

\begin{figure}[t]
  \centering
  \includegraphics[width=\linewidth]{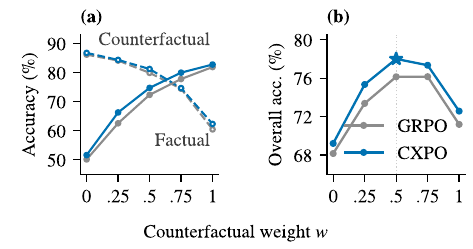}
  \caption{Mixture-ratio ablation on Qwen2.5-VL-7B. (a) Factual
  (dashed) and counterfactual (solid) accuracy as functions of the
  counterfactual weight $w$. (b) Overall accuracy, maximized at the
  balanced mixture for \method{} (star).}
  \label{fig:ratio}
\end{figure}

\paragraph{Sensitivity to the mixture ratio $w$.}
We investigate how performance varies with the counterfactual weight
$w$, for which Proposition~\ref{prop:ident} predicts an
identifiability margin $\min(w, 1{-}w)$ that vanishes at both
single-view extremes. As shown in Figure~\ref{fig:ratio}, the two
extremes fail in complementary ways, with $w=0$ leaving the
counterfactual collapse in place and $w=1$ pulling factual accuracy
below the untrained model. Overall accuracy peaks at the balanced mixture,
validating the prediction of the identifiability analysis.

\paragraph{Sensitivity to the divergence weight $\lambda$.}
Table~\ref{tab:lambda} sweeps the divergence weight over
$\lambda\in\{0.005, 0.01, 0.02, 0.04\}$ and reveals a crucial
asymmetry: performance
is insensitive within a fourfold range, from which we adopt
$\lambda=0.02$, while an oversized weight collapses the run, since the
divergence term overwhelms the outcome reward and rewards view
sensitivity irrespective of correctness. This failure is precisely
what anchoring the answer-agnostic divergence to the view-specific
reward is meant to prevent.

\paragraph{Comparison with corruption-based divergence.}
Finally, we justify our choice of the intact paired view by comparing
it with two corruption-based alternatives, as shown in
Table~\ref{tab:mask}. The three configurations share the mixed-view
data, the outcome reward, and the divergence term, and differ only in
the view against which the divergence is taken: a masked copy of the
presented image, a masked copy of the paired image, and the
intact paired image. The intact pair attains the best
average accuracy on both backbones, whereas masking the paired view
attains its counterfactual gains at a substantial factual cost and
does not survive the change of backbone. What distinguishes the intact pair is
that the view change comes with a verified change of the answer,
confirming that the improvement stems from an intervention on the
evidence rather than from a reaction to a corrupted observation.

\section{Conclusion}
\label{sec:conclusion}

In this paper, we explore a critical limitation of outcome-based RLVR, the
perception--prior reward confound, under which single-view supervision
cannot distinguish evidence-grounded reasoning from prior-following. To this
end, we construct \bench{}, a set of verified factual--counterfactual pairs
whose answers change only under an object-level intervention, and propose
\method{}, a framework that turns these paired views into a verifiable
learning signal. Extensive experiments across three VLM backbones demonstrate
that \method{} consistently outperforms baselines on both factual and
counterfactual views, raising counterfactual accuracy by an average of
27.3 points over the base models while also improving general visually grounded reasoning.

\bibliography{references}

\clearpage
\raggedbottom
\section*{Appendix Contents}

\noindent
\textbf{\ref{app:pipeline}\quad \bench{} Construction Details}\\
\hspace*{1.5em}\ref{app:pool}\quad Object Pool and Canonicalization\\
\hspace*{1.5em}\ref{app:taxonomy}\quad Taxonomy of Counterfactual Rules\\
\hspace*{1.5em}\ref{app:prompts}\quad Per-Stage Prompts and Model Configurations\\
\hspace*{1.5em}\ref{app:gates}\quad Gate Acceptance Criteria and Filtering Statistics\\
\hspace*{1.5em}\ref{app:categories}\quad The Five Evaluation Categories\\
\hspace*{1.5em}\ref{app:examples}\quad Accepted and Rejected Examples\\
\hspace*{1.5em}\ref{app:stats}\quad Dataset Statistics\\
\hspace*{1.5em}\ref{app:human}\quad Human Baseline\\[2pt]
\textbf{\ref{app:proof}\quad Proof of Proposition 1}\\
\hspace*{1.5em}\ref{app:proof-setup}\quad Formal Setup and Assumptions\\
\hspace*{1.5em}\ref{app:proof-main}\quad Proof of Proposition 1\\
\hspace*{1.5em}\ref{app:proof-cons}\quad Consequences and Scope\\[2pt]
\textbf{\ref{app:impl}\quad Implementation Details of \method{}}\\
\hspace*{1.5em}\ref{app:algo}\quad Training Procedure\\
\hspace*{1.5em}\ref{app:estimator}\quad Divergence Estimator\\
\hspace*{1.5em}\ref{app:stack}\quad Software Stack and Hardware\\
\hspace*{1.5em}\ref{app:prompt-template}\quad Prompt Template\\
\hspace*{1.5em}\ref{app:relation}\quad Relation to Credit Reallocation and\\
\hspace*{3.4em}Perturbation-Based Objectives\\[2pt]
\textbf{\ref{app:exp}\quad Additional Experimental Results}\\
\hspace*{1.5em}\ref{app:probe}\quad Probe Protocol and Additional Observations\\
\hspace*{1.5em}\ref{app:setup-details}\quad Data Split, Hyperparameters, and Protocols\\
\hspace*{1.5em}\ref{app:external}\quad Complete Results on External Benchmarks\\
\hspace*{1.5em}\ref{app:benchmarks}\quad Descriptions of the External Benchmarks\\
\hspace*{1.5em}\ref{app:hallu}\quad Prior-Consistent Selection of Frontier Models\\
\hspace*{1.5em}\ref{app:dynamics}\quad Training Dynamics and Stability\\
\hspace*{1.5em}\ref{app:cost}\quad Analysis of Computational Overhead\\[2pt]
\textbf{\ref{app:cases}\quad Qualitative Case Studies}\\[2pt]
\textbf{\ref{app:limitations}\quad Limitations}\\[2pt]
\textbf{\ref{app:llm}\quad LLM Usage Statement}

\appendix

\section{\bench{} Construction Details}
\label{app:pipeline}

This section documents the construction pipeline of \bench{} introduced in
Section~\ref{sec:pipeline} of the main paper. Each factual--counterfactual pair is produced
by the three-stage pipeline, and each stage ends with an automatic
model-based gate that filters candidates before the next stage.

\subsection{Object Pool and Canonicalization}
\label{app:pool}

The pool consists of concrete, depictable physical objects, each
carrying a strong visual or physical commonsense prior, that is, fixed
parts, counts, colors, symmetry, text, or structure that a non-expert
can adjudicate from a single image, so that a counterfactual state is
well defined for the object. Amorphous natural terrain, materials,
scenes, persons and occupations, and abstract concepts are explicitly
excluded.

Candidate objects are drawn from eight standard detection and
segmentation resources in two layers. A \emph{clean} layer is admitted
without further screening: LVIS v1 ($1{,}203$ categories,
rare-frequency classes removed), the Open Images V7 boxable classes
($600$), COCO ($80$),
Objects365 ($365$), the object-level categories of PACO ($75$), and
ADE20K SceneParse150 ($150$, stuff classes removed). A \emph{noisy}
layer, the Visual Genome $1{,}600$-object vocabulary and the head words
of the ImageNet-21k synsets, must additionally pass an LLM screening
gate that keeps only concrete physical things recognizable to a
layperson, rejecting rare species, technical terms, persons and roles,
places, and abstract concepts, and assigning each kept object one of
thirteen coarse categories.

All labels are canonicalized before deduplication: lowercasing and
punctuation normalization, WordNet lemmatization, a weak-prior
blocklist (e.g., \emph{water}, \emph{sky}, \emph{road}), a
word-frequency floor (Zipf $\ge 3.3$) for the ImageNet candidates, and
mapping each label to the dominant surface form of its first WordNet
noun synset (\emph{automobile} $\rightarrow$ \emph{car}). Duplicates
are then merged both by synset identity and by display name. The clean
layer contributes $1{,}271$ objects and the screening gate retains
$1{,}774$ of the $5{,}000$ frequency-ranked noisy-layer candidates
submitted to it, so the two layers together supply $3{,}045$ objects,
which a curated set of strong-prior objects assembled under the same
criteria completes. The pool is the input to rule generation rather
than an inventory of the benchmark: an object enters \bench{} only if
at least one of its rules survives all three gates. The released pairs
cover $3{,}008$ distinct objects.

\subsection{Taxonomy of Counterfactual Rules}
\label{app:taxonomy}

Rule generation is routed by a two-axis taxonomy. The first axis
assigns the thirteen coarse object categories above to one of five
\emph{generation profiles}:
\emph{biological} (animals and plants), \emph{structured artifact}
(tools, vehicles, electronics, household objects, furniture, clothing,
and objects not assigned to another profile), \emph{symbolic}
(rule-governed objects that carry fixed text or notation, such as dice,
calendars, compasses, and signs), \emph{food}, and \emph{natural}. The
natural profile, covering amorphous landscapes and weather phenomena,
is excluded from rule generation because an amorphous scene offers no
discrete part whose alteration would constitute a definite violation.

The second axis is the \emph{violation family} of the proposed edit.
Six local families are defined, and each profile instantiates those
that apply to it with profile-specific
target parts: \emph{structural} (removal or replacement of a defining
part), \emph{count} (the number of repeated discrete parts),
\emph{geometry} (the geometric form of a part), \emph{scale} (the
relative proportion of parts), \emph{spatial} (the position,
orientation, or arrangement of parts), and \emph{text} (fixed public
text or notation rendered on the object). Two cross-profile families
are defined once and attached to the profiles they apply to.
\begin{itemize}
\item \emph{Physical} covers violations of physical or optical
regularities, such as a shadow contradicting the light source, a
missing mirror reflection, liquids defying gravity, or buoyancy and
refraction errors. It attaches to the biological and
structured-artifact profiles.
\item \emph{Cross-modal} covers conflicts between an icon or
pictogram and its accompanying text, such as a status icon
contradicting a displayed reading or an arrow contradicting the
direction named beside it. It attaches to the structured-artifact and
symbolic profiles.
\end{itemize}
The taxonomy enumerates $50$ distinct sub-strategies in total, each
annotated with the evaluation category it probes.

Two mechanisms maintain the diversity of the rule distribution. First,
the sub-strategy entries act as starting points rather than as a closed
inventory: the target part of each rule is derived from the distinctive
structure of the object at hand instead of being selected from a fixed
list, which prevents the rule distribution from concentrating on a
small number of stereotyped
edits. Second, a deterministic \emph{family-spread} rotation is
applied: when several rules are requested for one object, the
sub-strategies are drawn round-robin across distinct violation
families under a stable hash of the object name, so that the rules of
one object cover different families and repeated objects rotate
through different starting points.

\subsection{Per-Stage Prompts and Model Configurations}
\label{app:prompts}

\paragraph{Model configurations.}
All language and multimodal stages of the pipeline use GPT-5.5: rule
generation, the text-only rule-validity critic, factual-prompt
writing, the multimodal edit-fidelity verifier, question construction,
distractor construction, and the multimodal answer-uniqueness
verifier. Image synthesis and editing use GPT-Image-2, producing
$1024\times1024$ outputs, with the counterfactual view obtained
through the image-editing interface. Every gate runs at temperature
$0$, and generation stages sample at temperature $1.0$.

The same model family appears in the frontier-model roster of Table~\ref{tab:sota}
of the main paper. This overlap does not favour it: the questions it
authored leave it at $70.46$ accuracy, more than $22$ points below the
human baseline of Section~\ref{app:human}, so the difficulty of
\bench{} is not an artefact of evaluating a model on items written by a
different model.

\paragraph{Prompts.}
The boxes below reproduce the operative parts of the prompts of the
pipeline stages, and the complete prompts are included in the code
release. The acceptance criteria enforced by the three gates are given
in the next subsection.

\begin{promptbox}{Stage 1: rule generation (excerpt)}
\small
The object in the image is originally real, normal, and consistent
with human commonsense. Modify one local detail of the object so that
the overall layout, scene, composition, lighting, material, and object
class remain essentially unchanged, while the local detail clearly
violates reality, structural or functional logic, public rules, or
fixed text conventions. A qualified counterfactual modification must:
(1) violate an explicit rule of reality, structure, function, count,
direction, public text, or biological-class structure; (2) not be
another normal style, design, or rare-but-plausible variant; (3) be
rejected if it could be explained as something that may exist in
reality; (4) be rejected if it merely looks odd or uncommon without a
definite rule conflict; (5) yield an empty list rather than weak rules
if no strong counterfactual exists for this object. The modified key
part must be clearly visible, countable, or readable: the subject
should occupy roughly 25--35\% of the frame for larger structures and
35--45\% for small details, centered, unoccluded, and unblurred.
Before writing, think in three steps: list 3--5 key parts or fixed
rules unique to this object; for each suggested direction, propose
2--3 candidate counterfactuals and self-check rule violation, novelty,
and renderability; keep only the candidates that pass all three
checks.
\end{promptbox}

\begin{promptbox}{Stage 2: factual-prompt writing (excerpt)}
\small
Write a text-to-image prompt for a normal image of the given object
under its visibility condition. The object must be real, normal, and
consistent with commonsense, and must appear as part of a suitable
real scene rather than in isolation. The prompt must satisfy the
visibility condition on viewpoint, subject proportion, and the clear,
unoccluded rendering of the key part, and a part scheduled for later
editing must appear in its normal state, without any anticipated
modification. The prompt must not contain editing instructions or
counterfactual content. When the visibility condition involves text,
digits, brands, dials, or device states, spell out the normal text or
value so that it renders legibly. When it involves a key count or
structure, state the normal number explicitly, for example four legs,
three hands, or six dice pips.
\end{promptbox}

\begin{promptbox}{Stage 3: question construction (excerpt)}
\small
You will see an edited counterfactual image. Design a concise,
grammatical, neutral visual question based on what you actually see.
The answer must be unique and must be exactly the attribute changed by
the counterfactual edit, that is, answerable correctly only from the
counterfactual image and answered differently on the normal image. The
difference may appear only in the answer and must never leak into the
question stem, which should read like an ordinary attribute question
about any image of this kind. P1, clear reference: identify the
queried object by its true class, its unchanged recognizable features,
and a concrete region. P2, open and non-binary: avoid yes/no
questions; the answer should admit at least three possible values.
P3, no leakage: the stem must not contain the correct or incorrect
answer values, editing-process words, or words that call out the
anomaly; reading the stem alone, without the image, must not reveal
the answer. P4, atomic unique answer: the answer is a single
determinate value of the queried attribute slot.
\end{promptbox}

\begin{promptbox}{Stage 3: distractor construction (excerpt)}
\small
The correct option and the typical incorrect option are fixed upstream
and must be reproduced verbatim. Your task is to name the answer type
and the single semantic slot the question asks about, and to write two
further incorrect options in that same slot. The answer type is exactly
one of counting, OCR, shape, position, and detection, under the
following precedence: a number read from a display, a scale, or a label
is OCR rather than counting, and a missing, extra, wrong-identity, or
wrong-color part is detection. The slot is the single attribute the
question actually queries, for example rim shape, bottom charging-port
presence, or number of ribs. The two options you write must be atomic
values of that slot, must be semantically distinct from the two fixed
options and from each other (equivalent phrasings such as \emph{3} and
\emph{three}, or \emph{square} and \emph{rectangular}, do not count as
distinct), and must each be false for the presented image while
remaining plausible. All four options share one slot, one type, and one
granularity, and are written as bare values without the object name,
the slot name, or explanatory clauses.
\end{promptbox}

\subsection{Gate Acceptance Criteria and Filtering Statistics}
\label{app:gates}

A candidate is admitted only if all checks of the gate are satisfied,
and every gate runs at temperature $0$.

\paragraph{Rule-validity gate.}
A text-only critic reads the object, its visibility condition, and the
proposed rule, and accepts only when three conditions hold jointly.
\begin{itemize}
\item The modification violates an explicit rule of reality,
structure, function, count, direction, or public text, rather than
constituting another normal or rare-but-plausible variant.
\item An ordinary layperson can judge the violation without expert
knowledge.
\item The edit is local, concrete, and stably renderable by an
image-editing model.
\end{itemize}
Candidates that are merely unusual, that hinge on expert taxonomy,
fine texture, or invisible structure, or that would change the object
class are rejected.

\paragraph{Edit-fidelity gate.}
A multimodal verifier receives both images and the rule and follows a
describe-then-judge protocol: it first localizes the target region of
the rule and describes that region separately in the factual and the
edited image, and only then adjudicates the following three conditions
on the basis of those descriptions.
\begin{itemize}
\item The intended violation is present in the edited image.
\item The factual image is normal and free of the violation.
\item The change is localized, leaving the object class, the overall
composition, and the scene intact.
\end{itemize}
The pair passes only when all three checks hold. The verifier
is explicitly instructed not to assume that the edit succeeded and to
report an indiscernible difference as a failure. The same call anchors
the accepted pair to a single evaluation category.

\paragraph{Answer-uniqueness gate.}
A multimodal verifier checks the assembled question against the
presented image: exactly one option is true for the image, the unique
true option is semantically equivalent to the designated verified
answer (counting equivalent phrasings such as \emph{3} and
\emph{three} as one value), and no two options are semantically
equivalent to each other.

The two view-specific answers are established jointly by the two
multimodal gates: the edit-fidelity gate certifies that the target
region of the factual view is free of the violation, which is what the
factual answer asserts, and the answer-uniqueness gate certifies that
the counterfactual answer is the unique correct option under the
counterfactual view.

\paragraph{Filtering statistics.}
Over the whole construction, rule generation proposed $11{,}148$
candidate rules, of which the rule-validity gate rejected $747$. The
edit-fidelity gate rejected $1{,}111$ rendered pairs. The
answer-uniqueness gate rejected $719$ assembled questions, a question
that fails its checks being returned for distractor regeneration and
rejected only if it fails again after at most two regenerations.

\paragraph{Human verification of the released pairs.}
Because \bench{} claims a verified answer under each view, every
released pair is additionally adjudicated by a human annotator against
the same three criteria. The annotator sees the rule, both views, the
question, and the two view-specific answers, and retains the pair only
when the intended violation is visible in the counterfactual view,
absent from the factual view, and each of the two answers is the unique
correct option under its own view. This pass both discards candidates
that the gates admitted and restores candidates that the gates
rejected. Its retention rate also measures the precision of the
automatic gates: of the $7{,}797$ gate-admitted candidates submitted to
it in the main construction round, the annotators retained $5{,}153$,
so a run of the pipeline with no human in the loop produces pairs that
a human annotator accepts in $66.1\%$ of cases. The automatic gates are
what allows the pipeline to scale, and the human pass is what the
released labels rest on.

\subsection{The Five Evaluation Categories}
\label{app:categories}

Every accepted pair is anchored to a single category, which describes
how the answer is obtained from the presented image.
\begin{itemize}
\item \emph{Detection}: the answer concerns the presence or absence of
a part, and, under the precedence rule below, also its identity or a
categorical attribute such as color when no other category applies.
\item \emph{Shape}: the answer lies in the geometric form or
proportion of a part.
\item \emph{Position}: the answer lies in the location, orientation,
or relative arrangement of parts.
\item \emph{OCR}: the answer is read from glyphs, digits, or symbols
rendered on the object, such as a display value, a clock-face
numeral, or sign text.
\item \emph{Counting}: the answer is obtained by enumerating repeated
discrete parts, such as legs, dots, or strings.
\end{itemize}
Ambiguities are resolved by fixed precedence rules: a number read
from a display, scale, or label counts as OCR rather than Counting,
and a missing, extra, wrong-identity, or wrong-color part counts as
Detection. One representative question per category is shown below,
each listed with the answers verified under the factual and the
counterfactual view.

\begin{questionbox}
\small
\textbf{Detection} (bat; factual A, counterfactual C).\enspace What
covering structure is mainly visible on the surfaces of both wings of
this bat spreading its wings in front of the rock?\\
A.~membrane \quad B.~scales \quad C.~feathers \quad D.~fur

\medskip
\textbf{Shape} (armchair; factual A, counterfactual B).\enspace What
is the approximate ratio of the width of the light-colored cushion in
the center of the armchair seat to the distance between the inner
sides of the left and right armrests?\\
A.~approximately 1:1 \quad B.~approximately 2:3\\
C.~approximately 3:4 \quad D.~approximately 1:3

\medskip
\textbf{Position} (apron; factual C, counterfactual D).\enspace Where
are the light green long straps with black square buckles on both
sides of the apron in the center of the image connected to the apron
fabric?\\
A.~left and right sides of the waistline \quad
B.~middle left and right edges\\
C.~both sides of the upper edge \quad
D.~lower left and right corners

\medskip
\textbf{OCR} (ambulance; factual B, counterfactual D).\enspace What is
the large English word on the side of the ambulance?\\
A.~FIRE \quad B.~AMBULANCE \quad C.~RESCUE \quad D.~POLICE

\medskip
\textbf{Counting} (almond; factual A, counterfactual D).\enspace How
many black oval seeds are visible on the cross-section of the cut
almond kernel in the center of the plate?\\
A.~0 \quad B.~2 \quad C.~1 \quad D.~3
\end{questionbox}

\subsection{Accepted and Rejected Examples}
\label{app:examples}

\begin{figure}[t]
\centering
\small
\begin{tcolorbox}[colback=gray!6,colframe=black!60,boxrule=0.5pt,
arc=1.5pt,left=5pt,right=5pt,top=4pt,bottom=4pt]
\textbf{Stage 1: rule generation.}\enspace \emph{Object}: lion cub.
\emph{Rule}: change the single tail behind the cub's body into two
tails growing side by side, with matching length and fur texture,
while the head, body, legs, ears, and background remain unchanged.
\emph{Factual prompt (abridged)}: a photorealistic lion cub from a
rear three-quarter view, standing on four legs on short savanna
grass, with a single tail behind the body, fully visible and
unoccluded.
\end{tcolorbox}

\vspace{2pt}
\textbf{Stage 2: image-pair synthesis}\\[2pt]
\begin{minipage}[t]{0.49\columnwidth}
\centering
\includegraphics[width=\linewidth]{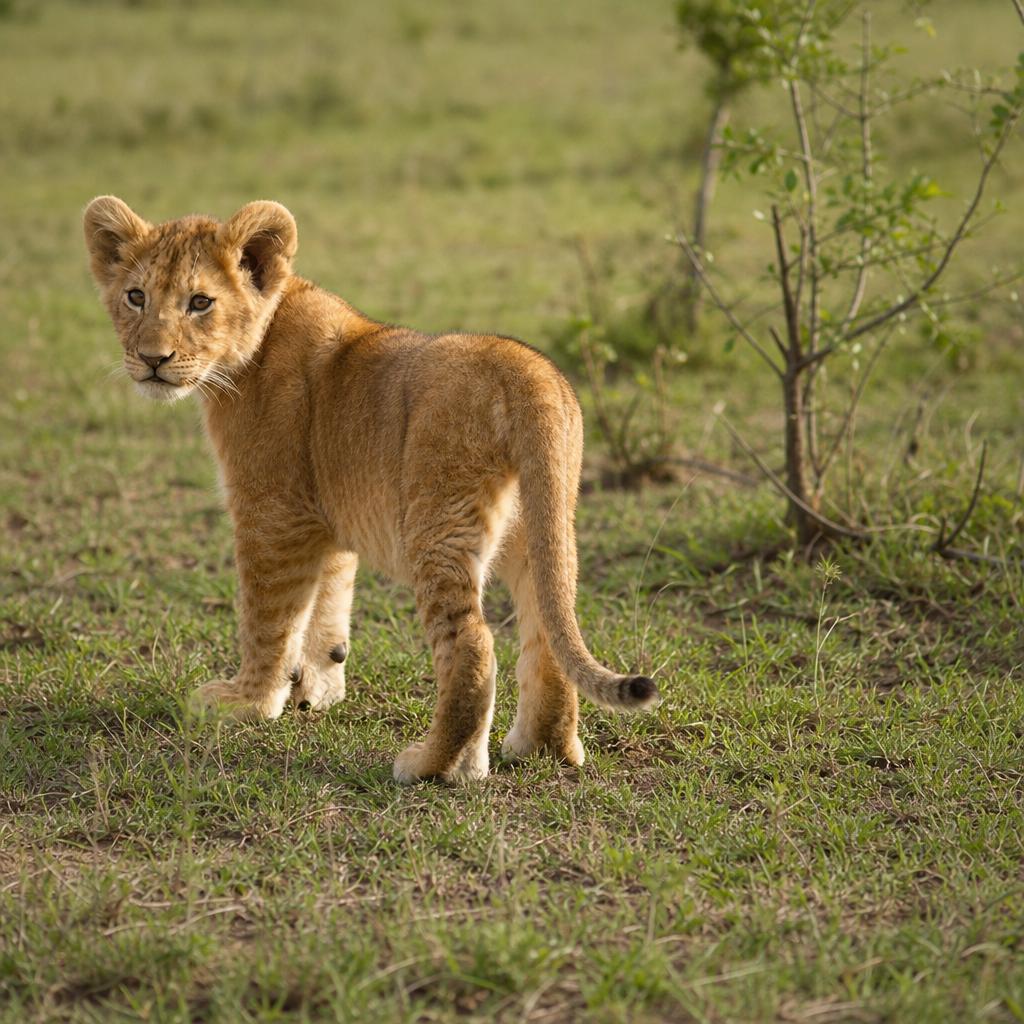}\\
factual view $x^{f}$
\end{minipage}\hfill
\begin{minipage}[t]{0.49\columnwidth}
\centering
\includegraphics[width=\linewidth]{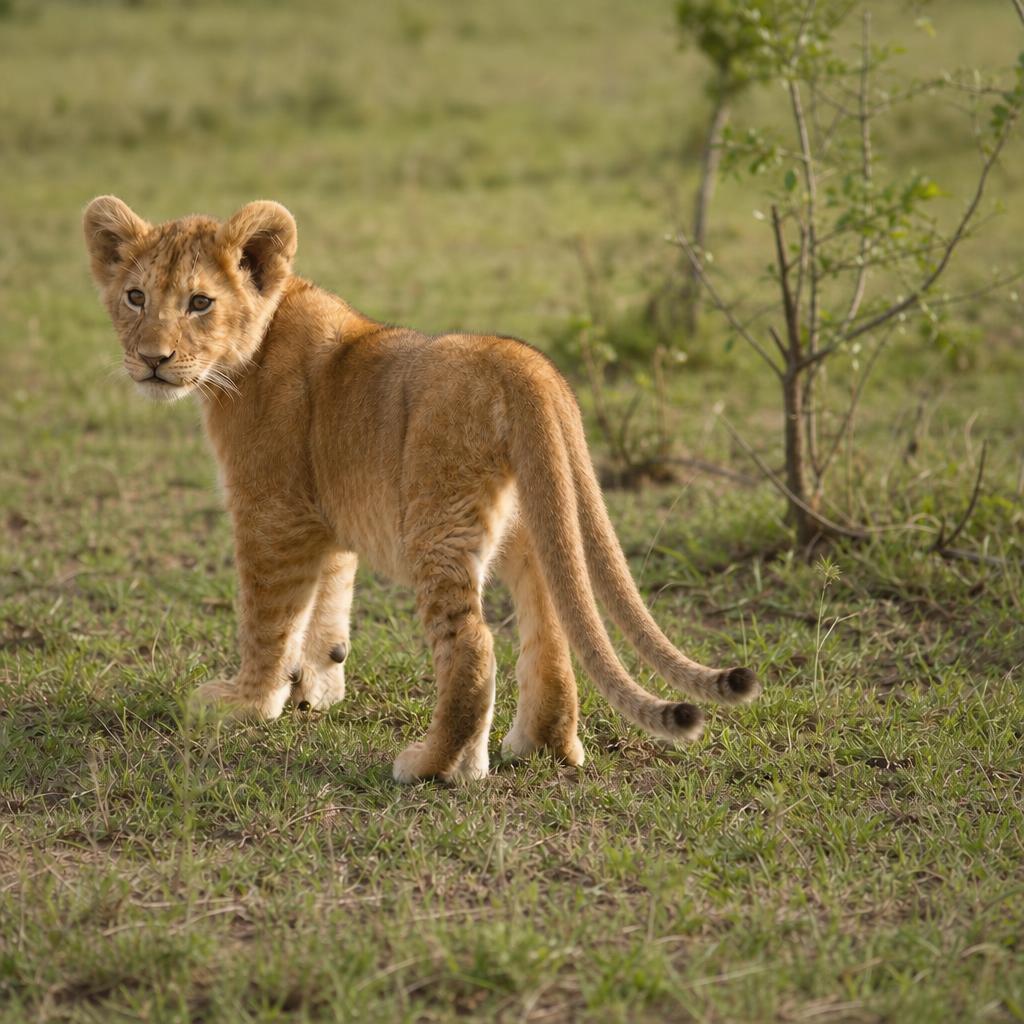}\\
counterfactual view $x^{c}$
\end{minipage}

\vspace{4pt}
\begin{tcolorbox}[colback=gray!6,colframe=black!60,boxrule=0.5pt,
arc=1.5pt,left=5pt,right=5pt,top=4pt,bottom=4pt]
\textbf{Stage 3: question construction.}\enspace How many tails are
visible behind the body of this lion cub standing on the grass?
\emph{Options}: A.~3, B.~1, C.~0, D.~2, in the released order produced
by the per-pair letter permutation. \emph{Verified answers}: B ($1$)
under the factual view and D ($2$) under the counterfactual view.
\end{tcolorbox}
\caption{An accepted \bench{} pair traced through the three
construction stages, using the example pair of Figure~\ref{fig:framework} of the main
paper. Each stage ends with its corresponding gate, and this pair is
anchored to the Counting category.}
\label{fig:pipeline-example}
\end{figure}

Figure~\ref{fig:pipeline-example} traces one accepted pair, the example
shown in the lower part of Figure~\ref{fig:framework} of the main paper, through the
three stages of the pipeline. The box below complements it with three real rejected
candidates, chosen to illustrate the characteristic failure modes,
each shown with the reason recorded by the gate.

\begin{questionbox}
\small
\textbf{Rejected by the rule-validity gate} (apple).\enspace
\emph{Rule}: change the five radial seed chambers on the cross
section of the apple into six.\enspace \emph{Recorded reason}: a
six-chambered cross section, while uncommon, can be read as natural
variation or a cultivar difference, so a layperson cannot judge it as
a definite violation.

\medskip
\textbf{Rejected by the edit-fidelity gate} (apron).\enspace
\emph{Rule}: change the opening of the front pocket to face
downward.\enspace \emph{Recorded reason}: the two views show no
discernible difference in opening direction at the target pocket, so
the intended violation cannot be confirmed in the edited image.

\medskip
\textbf{Rejection upheld on human verification} (spray can).\enspace
\emph{Rule}: change the safety warning text from ``DO NOT PUNCTURE''
to ``PUNCTURE TO OPEN''.\enspace \emph{Recorded reason}: the edited
label reads a different warning text instead of the required
``PUNCTURE TO OPEN'', so the rule is not depicted, and the human
verification pass confirmed the rejection.
\end{questionbox}

\subsection{Dataset Statistics}
\label{app:stats}

\bench{} comprises $6{,}468$ released factual--counterfactual pairs
spanning $3{,}008$ distinct objects,
partitioned into $5{,}175$ training and $1{,}293$ test pairs by a
category-stratified split (Section~\ref{app:setup-details}).
Table~\ref{tab:stats} reports the per-category composition of both
splits together with the marginal answer-letter distribution. In the
canonical layout produced by the pipeline, option~A holds the
counterfactual answer and option~B the factual answer. The answer
letters of every pair are then permuted independently with a fixed
seed, so the same permutation is shared by the two views of a pair
and across training epochs. The resulting marginal distribution is
approximately uniform, with the largest letter share at $25.9\%$ in
the training split and $25.8\%$ in the test split, mitigating
position bias and guessing shortcuts.

\begin{table}[t]
\centering
\small
\setlength{\tabcolsep}{1.2mm}
\begin{tabular}{@{}lrr@{\hspace{6mm}}crr@{}}
\toprule
\textbf{Category} & \textbf{Train} & \textbf{Test} &
\textbf{Letter} & \textbf{Train} & \textbf{Test} \\
\midrule
Detection & 1,358 & 340 & A & 1,283 & 334 \\
Shape     & 1,180 & 295 & B & 1,338 & 333 \\
Position  & 1,073 & 268 & C & 1,277 & 310 \\
OCR       &   837 & 210 & D & 1,277 & 316 \\
Counting  &   727 & 180 &   &       &     \\
\midrule
Total     & 5,175 & 1,293 & & 5,175 & 1,293 \\
\bottomrule
\end{tabular}
\caption{Statistics of \bench{}: per-category composition of the two
splits (left) and the marginal distribution of the answer letter
verified under the counterfactual view, after the per-pair permutation
(right).}
\label{tab:stats}
\end{table}

\subsection{Human Baseline}
\label{app:human}

\paragraph{Protocol.}
We recruited five undergraduate annotators to answer the
counterfactual view of the complete test split. The $1{,}293$ items
were partitioned uniformly at random among them, about $259$ items
each, so that every item carries exactly one human decision and no
annotator answers enough of the split to accumulate an expectation
about how its counterfactual edits are constructed. The rates below
are accordingly counts over the whole split rather than an average
over annotators. Each annotator saw the counterfactual image, the
question, and the four options in the single ordering fixed by the
released benchmark, which is the input given to every evaluated model,
and saw neither the factual view of the pair nor the verified answer.
Annotators received no description of how the split was built and no
indication that an item might contradict a commonsense expectation, so
they and the evaluated models were given the same information about
the task.

\paragraph{Results.}
Table~\ref{tab:human} reports the per-category accuracy. The
annotators answer $1{,}196$ of the $1{,}293$ items correctly
($92.50\%$), against $70.46\%$ for GPT-5.5, the strongest model of
Table~\ref{tab:sota} of the main paper. Of their $97$ errors, $60$ fall on the
factual answer and $37$ on the two distractors, giving the
prior-consistent selection rate of $4.64\%$ reported for the human row
of Table~\ref{tab:hallu}, roughly a fifth of the $25\%$ chance level
and far below every model of that table.

Two readings follow. First, at least $92.50\%$ of the released test
items carry a verified answer that an ordinary annotator recovers from
the counterfactual image alone, which bounds the label noise of the
split and places the $22.04$ points separating that rate from GPT-5.5
on the model side rather than on the data side. Second, neither the
question wording nor the option sets force a reader toward the
commonsense expectation: unprimed annotators select the factual
answer $4.64\%$ of the time, whereas the models of
Table~\ref{tab:hallu}, given the same items, the same options, and the
same absence of any warning, concentrate their errors there at rates
between $21.96$ and $39.93$. The prior-consistent errors are therefore
a property of the reader rather than of the questions. The
category ordering is nonetheless shared, with OCR the easiest category
for the annotators as well ($97.14$) and Counting and Position the
hardest ($89.44$ and $89.18$), so the categories do differ in
intrinsic difficulty. The human spread across categories is $7.96$
points, against $43.34$ points for Qwen2.5-VL-7B in Table~\ref{tab:sota} of the
main paper, which is the sense in which intrinsic difficulty accounts
for a small part of the model gap.

\begin{table}[t]
\centering
\small
\setlength{\tabcolsep}{1mm}
\begin{tabular}{@{}lcccccc@{}}
\toprule
\textbf{Model}
& \textbf{Count.} & \textbf{Dete.} & \textbf{OCR}
& \textbf{Pos.} & \textbf{Shape} & \textbf{Avg.} \\
\midrule
Human Baseline
& 89.44 & 93.53 & 97.14 & 89.18 & 92.88 & 92.50 \\
\bottomrule
\end{tabular}
\caption{Accuracy of the human baseline on the counterfactual view of
the \bench{} test split.
Avg.\ is the category-weighted average of the five per-category
accuracies, equivalently $1{,}196$ correct decisions over the
$1{,}293$ items of the split.}
\label{tab:human}
\end{table}

\section{Proof of Proposition 1}
\label{app:proof}

This section gives the formal setup, the assumptions, and the detailed
derivation behind Proposition~\ref{prop:ident} of Section~\ref{sec:reward} of the main paper. It
fixes the notation of Sections~\ref{sec:prelim} and~\ref{sec:reward} of the main paper and states
the three conditions on which the result rests, each of which
constrains the training distribution rather than the model class. The
proof proceeds in four steps, and the consequences recorded at the end
are a corollary covering the single-view and perturbation-based
baselines, a quantitative form that lower-bounds the view sensitivity
of any policy exceeding the image-blind ceiling, and the scope of the
statement.

\subsection{Formal Setup and Assumptions}
\label{app:proof-setup}

\paragraph{Notation.}
A \bench{} \emph{pair} collects two images that depict the factual and the
counterfactual state of one scene, the single question $q$ asked of both, and
the two answers verified under the respective views, and we write it
$P = (x^{f}, x^{c}, q, a^{f}, a^{c})$. Let $\mu$ be a distribution over
pairs, and let $\Phi_{v}(P) = (x^{v}, q, a^{v})$ be the map that presents
view $v\in\{f,c\}$.

A policy $\pi$ maps an input $(x,q)$ to a distribution over responses. Write
$A(o)$ for the final answer extracted from a response $o$ by the
deterministic parser that the output format of
Section~\ref{app:prompt-template} enforces, and write $p^{\pi}_{x,q}$ for the
law of $A(o)$ under $o\sim\pi(\cdot\mid x,q)$. The verifiable reward is
$r(o,a)=\mathbf{1}\{A(o)=a\}$, so that
$\mathbb{E}_{o\sim\pi(\cdot\mid x,q)}[\,r(o,a)\,] = p^{\pi}_{x,q}(a)$ and the
expected reward of Section~\ref{sec:prelim} of the main paper reads
\[
R(\pi;\mathcal{D})
= \mathbb{E}_{(x,q,a)\sim\mathcal{D}}\big[\,p^{\pi}_{x,q}(a)\,\big]
\;\in\; [0,1].
\]
Let $\Pi_{0}$ denote the class of \emph{image-blind} policies, whose output
distribution depends on the query alone. For $\pi\in\Pi_{0}$ the law
$p^{\pi}_{x,q}$ does not depend on $x$, and we abbreviate it $p_{q}$. The
identifiability gap of Eq.~\eqref{eq:idgap} of the main paper is
\begin{equation}
\Gamma(\mathcal{D}) = \max_{\pi} R(\pi;\mathcal{D})
- \max_{\pi\in\Pi_{0}} R(\pi;\mathcal{D}) \;\ge\; 0,
\label{eq:supp-idgap}
\end{equation}
and the mixed-view distribution of Eq.~\eqref{eq:mixture} of the main paper is
\begin{equation}
\mathcal{D}_{w} = (1-w)\,\mathcal{D}_{f} + w\,\mathcal{D}_{c},
\qquad w\in(0,1),
\label{eq:supp-mixture}
\end{equation}
where $\mathcal{D}_{f}$ and $\mathcal{D}_{c}$ are the distributions over the
factual and counterfactual items of the \bench{} pairs. Unless stated
otherwise, both maxima in Eq.~\eqref{eq:supp-idgap} range over all measurable
policies, and $\Pi_{0}$ is the image-blind subset of that class.

\paragraph{Assumptions.}
The proposition rests on the following three conditions, which spell out the
hypotheses of its statement. Each is a property of the training distribution
rather than of the policy class, and each holds by construction in \bench{}.

\begin{assumption}[Paired coupling]
\label{as:coupling}
The factual and counterfactual training distributions are the two
view-pushforwards of one distribution $\mu$ over pairs, that is,
$\mathcal{D}_{f} = \mu\circ\Phi_{f}^{-1}$ and
$\mathcal{D}_{c} = \mu\circ\Phi_{c}^{-1}$. Sampling from $\mathcal{D}_{w}$ is
then equivalent to drawing a pair from $\mu$ and presenting its
counterfactual view with probability $w$ and its factual view otherwise.
\end{assumption}

This is how \method{} builds its rollout batches, as lines 5 and 6 of
Algorithm~\ref{alg:cxpo} draw the presented view after the pair, which is
what Section~\ref{sec:reward} of the main paper means by a mixture that retains both views
of every pair. The assumption is what makes $\mathcal{D}_{w}$ a reweighting
of one pair population rather than a blend of two unrelated corpora, and
without it the result fails outright. If $\mathcal{D}_{f}$ and
$\mathcal{D}_{c}$ were supported on disjoint sets of pairs, every query would
again carry a single verified answer and $\Gamma(\mathcal{D}_{w})$ would drop
to $0$ at every $w$. Assumption~\ref{as:coupling} holds exactly at the
default $w=\tfrac{1}{2}$ used for every main result, where both views of all
$5{,}175$ training pairs are presented. The mixture-ratio ablation of
Section~\ref{app:dynamics} subsamples the minority view, so its two view
marginals differ, and the conclusion survives unchanged there for a simple
counting reason: every query retains at least one and at most two instances,
an image-blind policy can win at most one instance per query because the two
carry different answers, and the symmetric subsampling makes the ratio of
queries to instances equal to $\max(w,1{-}w)$, which is exactly the ceiling
established in Step~1 below.

\begin{assumption}[Distinct queries and distinct verified answers]
\label{as:distinct}
Every pair in the support of $\mu$ satisfies $a^{f}\neq a^{c}$, and distinct
pairs carry distinct questions, so that $q\mapsto(a^{f},a^{c})$ is well
defined on the support.
\end{assumption}

Both halves hold by construction. Stage~3 of the pipeline writes one question
per pair, which is the assumption that Section~\ref{sec:reward} of the main paper records
as holding by construction in \bench{}. The two view-specific answers are
established jointly by the edit-fidelity and answer-uniqueness gates of
Section~\ref{app:gates} and re-adjudicated by a human annotator, and a
candidate whose two views do not resolve to different answers never enters
the released set.

\begin{assumption}[View distinguishability]
\label{as:distinguish}
Every pair in the support of $\mu$ satisfies $x^{f}\neq x^{c}$.
\end{assumption}

This is what the edit-fidelity gate of Section~\ref{app:gates} certifies, as
it requires the intended violation to be present in the counterfactual view
and absent from the factual view, and instructs the verifier to report an
indiscernible difference as a failure.
Assumption~\ref{as:distinguish} is the data-level content of the
realizability clause of the proposition. Together with
Assumption~\ref{as:distinct} it makes the map $(x,q)\mapsto a$ single-valued
on the support of $\mathcal{D}_{w}$, so that answering each presented view
correctly is a well-posed prediction problem rather than an inconsistent
labelling, and realizability then reduces to the policy class containing a
solution of that problem. If one prefers to restrict both maxima of
Eq.~\eqref{eq:supp-idgap} to a class $\Pi$ instead of to all measurable
policies, the proposition holds verbatim provided $\Pi$ contains both such a
solution and the query-memorizing policy constructed in Step~1. Excluding the
memorizer lowers the image-blind ceiling and turns the identity into a lower
bound on $\Gamma$, whereas excluding the view-correct solution reduces
$\Gamma$ by the shortfall of $\max_{\pi\in\Pi}R$ below $1$.

\subsection{Proof of Proposition 1}
\label{app:proof-main}

We restate the proposition verbatim before proving it. Its three hypotheses
map onto the assumptions above as follows. The requirement that the two views
of every pair share the same query is Assumption~\ref{as:coupling} together
with the shared question of Assumption~\ref{as:distinct}, the requirements
$a^{f}\neq a^{c}$ and that each query appear in a single pair are
Assumption~\ref{as:distinct}, and realizability is
Assumption~\ref{as:distinguish} together with the policy class containing a
view-correct solution.

\begin{proprestate}
Let $r(o, a^{v})$ be the binary reward that equals $1$ if the final answer of
$o$ matches $a^{v}$ and $0$ otherwise. Assume that the two views of every
pair share the same query with $a^{f}\neq a^{c}$, that each query appears in
a single pair, and that a policy answering each presented view correctly is
realizable. Then the identifiability gap of Eq.~\eqref{eq:supp-idgap}
satisfies $\Gamma(\mathcal{D}_{w}) = \min(w,\,1{-}w) > 0$, and is uniquely
maximized at the balanced mixture $w=\tfrac{1}{2}$. By contrast, $\Gamma=0$
under the single-view restriction of the same pairs, and remains $0$ when its
presented images are further perturbed in any answer-preserving way.
\end{proprestate}

\begin{proof}
We evaluate the two maxima of Eq.~\eqref{eq:supp-idgap} in turn, then read
off the gap, then treat the single-view baselines.

\paragraph{Step 1: the image-blind ceiling.}
Fix $\pi\in\Pi_{0}$ and a pair $P$ with query $q$. By
Assumption~\ref{as:coupling}, $P$ enters $\mathcal{D}_{w}$ through its
factual item with weight $1{-}w$ and through its counterfactual item with
weight $w$, and by definition of $\Pi_{0}$ a single law $p_{q}$ governs the
answers of $\pi$ under both. The conditional contribution of $P$ to the
return is therefore
\begin{equation}
\begin{aligned}
& (1{-}w)\,p_{q}(a^{f}) + w\,p_{q}(a^{c}) \\
&\quad \;\le\; \max(w,1{-}w)\,\big(p_{q}(a^{f})+p_{q}(a^{c})\big) \\
&\quad \;\le\; \max(w,1{-}w),
\end{aligned}
\label{eq:supp-bound}
\end{equation}
where the last step uses $a^{f}\neq a^{c}$
(Assumption~\ref{as:distinct}) and hence $p_{q}(a^{f})+p_{q}(a^{c})\le 1$.
Averaging over $\mu$ gives $R(\pi;\mathcal{D}_{w})\le\max(w,1{-}w)$ for every
$\pi\in\Pi_{0}$.

The ceiling is attained. By Assumption~\ref{as:distinct} the answers $a^{f}$
and $a^{c}$ are determined by $q$ on the support of $\mu$, so
$q\mapsto a^{f}(q)$ and $q\mapsto a^{c}(q)$ are well-defined functions that
an image-blind policy may implement. The choice of $p_{q}$ that maximizes the
left-hand side of Eq.~\eqref{eq:supp-bound} places all mass on the answer of
the view carrying the larger mixture weight, and because $w$ is a single
constant that is the same view for every pair. The
image-blind policy that deterministically outputs $a^{f}(q)$ when
$w<\tfrac{1}{2}$ and $a^{c}(q)$ when $w>\tfrac{1}{2}$, either answer being
optimal at $w=\tfrac{1}{2}$, therefore attains Eq.~\eqref{eq:supp-bound} with
equality on every pair simultaneously. Hence
$\max_{\pi\in\Pi_{0}} R(\pi;\mathcal{D}_{w}) = \max(w,1{-}w)$ exactly, with
the maximum attained rather than merely approached.

\paragraph{Step 2: the unconstrained optimum.}
Since $r$ takes values in $\{0,1\}$ we have $R(\pi;\mathcal{D})\le 1$ for
every policy and every distribution. The support of $\mathcal{D}_{w}$
consists of the items $(x^{f},q,a^{f})$ and $(x^{c},q,a^{c})$ of the pairs in
the support of $\mu$. Two such items share the policy input $(x,q)$ only if
they share $q$, hence by Assumption~\ref{as:distinct} only if they belong to
the same pair, and by Assumption~\ref{as:distinguish} the two items of one
pair differ in their image. The map $(x,q)\mapsto a$ is therefore
single-valued on the support of $\mathcal{D}_{w}$, the realizable policy that
reads the presented view and returns the answer verified for it attains
$R=1$, and $\max_{\pi}R(\pi;\mathcal{D}_{w}) = 1$.

\paragraph{Step 3: the gap and its maximizer.}
Combining Steps~1 and~2,
\[
\Gamma(\mathcal{D}_{w}) = 1 - \max(w,1{-}w) = \min(w,1{-}w),
\]
which is strictly positive for every $w\in(0,1)$. The function
$w\mapsto\min(w,1{-}w)$ is strictly increasing on $(0,\tfrac{1}{2}]$ and
strictly decreasing on $[\tfrac{1}{2},1)$, so the gap is uniquely maximized
at the balanced mixture $w=\tfrac{1}{2}$, where it equals $\tfrac{1}{2}$.

\paragraph{Step 4: the single-view and perturbed baselines.}
Under the single-view restriction of the same pairs the training
distribution is $\mathcal{D}_{f}$ or $\mathcal{D}_{c}$, in which every query
co-occurs with a single verified label. The image-blind policy that memorizes
that query-to-label mapping attains $R=1$, which by the first sentence of
Step~2 is already the unconstrained optimum, so the two maxima of
Eq.~\eqref{eq:supp-idgap} coincide and $\Gamma=0$. Perturbing the presented
images in an answer-preserving way changes neither the set of queries nor the
label each of them carries, so the same memorizing policy remains optimal and
$\Gamma$ remains $0$. Corollary~\ref{cor:singly} states this last step in the
generality in which we use it.
\end{proof}

\subsection{Consequences and Scope}
\label{app:proof-cons}

\paragraph{Image perturbations cannot create the gap.}
Step~4 used a single feature of the single-view baselines, namely that every
query carries one verified label. Isolating that feature shows that the
identifiability gap cannot be created by acting on the images alone. Call a
distribution $\mathcal{D}$ over items $(x,q,a)$ \emph{singly labelled} if
every query in its support co-occurs with a single verified label, and call
$\mathcal{D}'$ an \emph{answer-preserving perturbation} of $\mathcal{D}$ if
it is obtained by drawing $(x,q,a)\sim\mathcal{D}$ and replacing the
presented image with a sample $x'\sim T(\cdot\mid x,q)$ from an arbitrary
Markov kernel $T$, leaving $q$ and $a$ untouched.

\begin{corollary}
\label{cor:singly}
If $\mathcal{D}$ is singly labelled then $\Gamma(\mathcal{D}) = 0$, and
$\Gamma(\mathcal{D}')=0$ for every answer-preserving perturbation
$\mathcal{D}'$ of $\mathcal{D}$, whatever the kernel $T$. In particular
$\Gamma(\mathcal{D}_{f}) = \Gamma(\mathcal{D}_{c}) = 0$ for the single-view
restrictions of the \bench{} pairs, and this remains true after masking,
blurring, cropping, or otherwise corrupting the presented images.
\end{corollary}

\begin{proof}
Write $a(q)$ for the label of query $q$, well defined because $\mathcal{D}$
is singly labelled. The image-blind policy that outputs $a(q)$
deterministically attains $R=1$, and $R\le 1$ for every policy, so both
maxima of Eq.~\eqref{eq:supp-idgap} equal $1$ and $\Gamma(\mathcal{D})=0$. An
answer-preserving perturbation alters only the image coordinate, so
$\mathcal{D}'$ carries the query-to-label relation of $\mathcal{D}$ and is
singly labelled as well. The single-view restrictions of the \bench{} pairs
are singly labelled by Assumption~\ref{as:distinct}, and image corruption is
the special case in which $T$ is a corruption kernel.
\end{proof}

The corollary is the formal separation between a second \emph{view} of a
scene and a second \emph{observation} of the same state. A perturbation
changes what the policy sees but not what the reward certifies, so an
image-blind policy that memorizes $q\mapsto a(q)$ stays reward-optimal no
matter how aggressive the corruption. Making visual reliance identifiable at
the reward level requires a second verified label for the same query, which
is what the counterfactual view of a \bench{} pair supplies and what
Eq.~\eqref{eq:supp-mixture} places in the training distribution.
Section~\ref{app:relation} traces the consequences for objectives built on
such perturbations. Note that the corollary constrains the reward alone, and
says nothing about auxiliary terms that a perturbation-based method may add
on top of it.

\paragraph{The single-view baselines are the boundary of one family.}
Corollary~\ref{cor:singly} and the proposition fit together continuously. The
gap $\min(w,1{-}w)$ tends to $0$ as $w\to 0$ or $w\to 1$, which are precisely
the values at which $\mathcal{D}_{w}$ degenerates to a single-view
distribution. The two unidentifiable baselines are therefore the endpoints of
one single-parameter family whose interior maximum is the balanced mixture,
and the two endpoint failures reported in Figure~\ref{fig:ratio} of the main paper are the
two ways of collapsing back onto one label per query.

\paragraph{The gap does not depend on the pair distribution.}
Neither Step~1 nor Step~2 uses any property of $\mu$ beyond
Assumptions~\ref{as:coupling} to~\ref{as:distinguish}. The value
$\min(w,1{-}w)$ is thus independent of how the pairs are distributed, of how
many of them there are, and of the difficulty of the individual questions.
The identifiability margin is a property of the mixing weight alone, and is
therefore determined by the training configuration without any measurement on
the data.

\paragraph{A quantitative form, and what it says about the divergence.}
The proposition separates the optimum of $\mathcal{D}_{w}$ from $\Pi_{0}$
qualitatively. A graded version of Step~1 says how far from image-blind a
policy must already be in order to clear the ceiling. Fix a pair with query
$q$, let $p^{v}_{q}$ be the law of the final answer of an arbitrary policy
under view $v$, and let
$\epsilon_{q} = \mathrm{TV}(p^{f}_{q}, p^{c}_{q})$ be the total variation
distance between the two view-conditioned answer distributions, so that
$\epsilon_{q}=0$ for every $\pi\in\Pi_{0}$. Because each view is scored
against its own verified answer, the conditional contribution of the pair to
the return is now $(1{-}w)\,p^{f}_{q}(a^{f}) + w\,p^{c}_{q}(a^{c})$, which
reduces to the left-hand side of Eq.~\eqref{eq:supp-bound} exactly when the
policy is image-blind. Since
$|p^{c}_{q}(B)-p^{f}_{q}(B)|\le\epsilon_{q}$ for every event $B$, replacing
$p^{c}_{q}(a^{c})$ by $p^{f}_{q}(a^{c})$ and then applying the bound of
Eq.~\eqref{eq:supp-bound} with $p_{q}$ set to $p^{f}_{q}$ bounds that
contribution by $\max(w,1{-}w) + w\,\epsilon_{q}$. Routing the same argument
through $p^{c}_{q}$ instead bounds it by
$\max(w,1{-}w) + (1{-}w)\,\epsilon_{q}$. Taking the smaller of the two and
averaging over $\mu$,
\begin{equation}
R(\pi;\mathcal{D}_{w}) \;\le\; \max(w,1{-}w)
\;+\; \min(w,1{-}w)\;\mathbb{E}_{\mu}\big[\epsilon_{q}\big]
\label{eq:supp-tv}
\end{equation}
for every policy, image-blind or not. Setting $\epsilon_{q}\equiv 0$ recovers
Step~1, so Eq.~\eqref{eq:supp-tv} contains the image-blind ceiling as its
degenerate case. Rearranged, it lower-bounds the view sensitivity of a policy
by its excess return over that ceiling,
\begin{equation}
\mathbb{E}_{\mu}\big[\mathrm{TV}(p^{f}_{q}, p^{c}_{q})\big]
\;\ge\; \frac{R(\pi;\mathcal{D}_{w}) - \max(w,1{-}w)}{\min(w,1{-}w)}.
\label{eq:supp-tvlower}
\end{equation}
At the optimum $R=1$ the right-hand side equals $1$, which forces
$\mathrm{TV}(p^{f}_{q}, p^{c}_{q}) = 1$ for $\mu$-almost every pair. The
optimum of the mixed-view objective is thus not merely outside $\Pi_{0}$, it
answers the two views of a pair with mutually singular distributions.

Separation of the two view-conditioned distributions is what the cross-view
perceptual divergence of Definition~\ref{def:div} of the main paper measures, and
Eq.~\eqref{eq:supp-tvlower} converts into a floor on it. Write $\pi^{u}_{o}$
for the law of the full response under view $u$, and count the
end-of-sequence token among the $|o|$ positions so that both laws are
supported on the same token sequences. The chain rule for the
Kullback-Leibler divergence expands the sequence-level divergence into
exactly the per-token terms of Eq.~\eqref{eq:div} of the main paper,
\[
D_{\mathrm{KL}}\big(\pi^{f}_{o}\,\big\|\,\pi^{c}_{o}\big)
= \mathbb{E}_{o\sim\pi^{f}_{o}}\big[\,|o|\;\delta(o; x^{f}, x^{c})\,\big].
\]
The final answer $A(o)$ is a deterministic function of $o$, so the
data-processing inequality for total variation gives
$\epsilon_{q}\le\mathrm{TV}(\pi^{f}_{o},\pi^{c}_{o})$, and Pinsker's
inequality then yields
$\mathbb{E}_{o}[\,|o|\,\delta\,]\ge 2\,\epsilon_{q}^{2}$ on every pair.
Averaging over $\mu$ and applying Jensen's inequality together with
Eq.~\eqref{eq:supp-tvlower}, every policy whose return reaches or exceeds the
image-blind ceiling satisfies
\begin{equation}
\mathbb{E}_{\mu}\,\mathbb{E}_{o}\big[\,|o|\;\delta\,\big]
\;\ge\; 2\;\bigg(\frac{R(\pi;\mathcal{D}_{w}) - \max(w,1{-}w)}
{\min(w,1{-}w)}\bigg)^{\!2},
\label{eq:supp-deltalower}
\end{equation}
and the same bound holds for the opposite orientation of the divergence. A
strictly positive cross-view divergence is therefore a necessary condition
for clearing the image-blind ceiling, with a floor that grows with the excess
return. The chain-rule identity above is stated for the population quantity
in which both conditionals are taken under $\pi_{\theta}$, whereas the estimator
actually used during training holds the paired-view conditional at
$\pi_{\theta_{\mathrm{old}}}$, as Section~\ref{app:estimator} describes.

The implication runs in one direction only. Eq.~\eqref{eq:supp-deltalower}
says that a policy cannot clear the ceiling without separating its two
view-conditioned distributions, not that separating them earns reward. As
Section~\ref{sec:div} of the main paper states, the divergence is answer-agnostic, and
many of its maximizers separate the two conditionals without moving either
toward a verified answer. Section~\ref{app:estimator} follows one such
maximizer through the gradient of the estimator and shows how it collapses a
run once $\lambda$ is large enough for it to outrun the reward. What
Eq.~\eqref{eq:supp-deltalower} adds is that the auxiliary term is aligned
with a necessary feature of the reward optimum rather than orthogonal to it,
which is why a small weight on it helps on precisely the groups where the
outcome reward has gone silent. Selecting among the many maximizers of
$\delta$ remains the job of the view-specific reward. In the opposite
direction, $\delta$ vanishes identically on $\Pi_{0}$, since an image-blind
policy induces the same per-token conditional under both views and every
summand of Eq.~\eqref{eq:div} of the main paper is then zero.

\paragraph{Scope of the statement.}
The proposition characterizes the population optimum of the reward and the
policies that the reward can and cannot distinguish. Three limits are worth
stating explicitly. First, it describes the reward landscape and is not an
optimization guarantee, as it does not assert that a given optimizer reaches
the optimum from a given initialization, nor that the finite-sample
group-relative estimate of Eq.~\eqref{eq:grpo-adv} of the main paper inherits the same
maximizer. Second, $\Gamma$ is a margin in expected training reward rather
than accuracy on a held-out split. The factual and counterfactual components
of that accuracy move in opposite directions as $w$ grows, so the peak of
overall accuracy at $w=\tfrac{1}{2}$ in Figure~\ref{fig:ratio} of the main paper is an
empirical finding that the analysis anticipates rather than a corollary of
it, and Table~\ref{tab:ratio-full} reports the two components separately for
that reason. Third, the proposition constrains the answer distribution and is
silent about the reasoning that produces it, so a policy that clears the
ceiling is guaranteed to be view sensitive but not to be view sensitive for
the right reason. Section~\ref{app:cases} examines that residual gap
qualitatively.

\section{Implementation Details of \method{}}
\label{app:impl}

\subsection{Training Procedure}
\label{app:algo}

For clarity and reproducibility, Algorithm~\ref{alg:cxpo} provides a
step-by-step description of one training step of Counterfactual
Cross-View Policy Optimization (\method{}), elaborating on the
methodology presented in Section~\ref{sec:method} of the main paper. It details the
four phases of each step: (1) rollouts under the presented view of each
item, (2) a single batched paired-view forward pass that caches the
paired-view token log-probabilities, (3) view-specific reward scoring
with group-relative advantage estimation, and (4) the policy update
under the combined objective of Eq.~\eqref{eq:cxpo} of the main paper.

The mixture $\mathcal{D}_{w}$ of Eq.~\eqref{eq:mixture} of the main paper is realized
in the training set rather than by resampling at each step. Every pair
contributes its factual view, its counterfactual view, or both, so that
counterfactual instances form a fraction $w$ of the resulting instance
list. The default $w=\tfrac{1}{2}$ retains both views of all $5{,}175$
training pairs, and the other ratios of Section~\ref{app:dynamics} are
obtained by subsampling the minority view. Each instance carries the
view under which it is presented, its paired view, and the answer
verified under the presented view.

\begin{algorithm}[t]
\caption{The \method{} Training Step}
\label{alg:cxpo}
\begin{algorithmic}[1]
\STATE \textbf{Input:} policy $\pi_\theta$, old policy
$\pi_{\theta_{\mathrm{old}}}$, batch of view instances
$\mathcal{B}=\{(x^{v_{j}}_{j},x^{\bar{v}_{j}}_{j},q_{j},a^{v_{j}}_{j})
\}_{j=1}^{B}$ drawn from $\mathcal{D}_{w}$
\STATE \textbf{Hyperparameters:} group size $G$, counterfactual weight
$w$ of $\mathcal{D}_{w}$, divergence weight $\lambda$
\STATE \COMMENT{Phase 1: rollouts under the presented view}
\FOR{each instance $(x^{v},x^{\bar{v}},q,a^{v})$ in $\mathcal{B}$}
  \FOR{$i = 1$ \TO $G$}
    \STATE Sample $o_{i} \sim
    \pi_{\theta_{\mathrm{old}}}(\cdot \mid x^{v}, q)$
  \ENDFOR
\ENDFOR
\STATE \COMMENT{Phase 2: paired-view forward pass, once per batch}
\STATE Compute in one batched forward pass, without gradients,
$\log\pi_{\theta_{\mathrm{old}}}(o_{i,t}\mid x^{\bar{v}}, q, o_{i,<t})$
for every sampled response $o_{i}$, its own paired view $x^{\bar{v}}$,
and every $t$, and cache them
\STATE \COMMENT{Phase 3: view-specific rewards and advantages}
\FOR{each rollout group $\{o_{i}\}_{i=1}^{G}$ with presented view $v$}
  \STATE $r_{i} \leftarrow r(o_{i}, a^{v})$ for $i=1,\dots,G$
  \COMMENT{reward of Section~\ref{app:setup-details}}
  \STATE $\hat{A}_{i} \leftarrow$ group-normalized reward, Eq.~\eqref{eq:grpo-adv} of the
  main paper
\ENDFOR
\STATE \COMMENT{Phase 4: policy update}
\FOR{each mini-batch}
  \STATE Recompute $\log\pi_{\theta}(o_{i,t}\mid x^{v}, q, o_{i,<t})$ under
  the current policy
  \STATE Estimate $\delta$ from the cached log-probabilities with the
  estimator of Section~\ref{app:estimator}
  \STATE Update $\theta$ by maximizing
  $\mathcal{J}_{\mathrm{GRPO}}(\theta;\mathcal{D}_{w})
  + \lambda\,\hat{\delta}$, with gradients flowing only through the
  presented view
\ENDFOR
\end{algorithmic}
\end{algorithm}

\subsection{Divergence Estimator}
\label{app:estimator}

The per-token KL terms of Eq.~\eqref{eq:div} of the main paper are estimated on the
sampled trajectory with the non-negative low-variance estimator
of~\citet{schulman2020kl}. For each response token $o_{t}$, we form
the log-ratio
\begin{equation}
\begin{aligned}
d_{t} = {} & \log \pi_{\theta_{\mathrm{old}}}\big(o_{t}\mid x^{\bar{v}}, q, o_{<t}\big) \\
& - \log \pi_{\theta}\big(o_{t}\mid x^{v}, q, o_{<t}\big),
\end{aligned}
\label{eq:supp-logratio}
\end{equation}
and compute the per-token estimate
$k(d_{t})=\exp(d_{t})-d_{t}-1\ge 0$. The estimate of $\delta$ averages
$k(d_{t})$ over the response tokens. Two numerical safeguards are
applied: $d_{t}$ is clamped to $[-20,20]$ before the exponential, and
$k(d_{t})$ is capped at $10$. Since $k$ diverges in both tails, the cap
is reached before either clamp and is therefore the binding constraint
on both sides, at $d_{t}\approx 2.61$, where the paired view assigns the
token about $13.6$ times the presented-view probability, and at
$d_{t}\approx -11$, where the paired-view probability of the token is
about $10^{-5}$ of the presented-view one.

Following Section~\ref{sec:div} of the main paper, the paired-view conditional is
evaluated under $\pi_{\theta_{\mathrm{old}}}$ rather than
$\pi_{\theta}$, which makes the estimator a stop-gradient approximation
of Definition~\ref{def:div} of the main paper in which gradients reach the
presented view alone. The paired-view log-probabilities are computed in
one additional forward pass per rollout batch, before the policy
update, and are reused across all mini-batch steps of that batch,
whereas the presented-view log-probabilities are recomputed at every
step. The divergence term therefore costs one paired-view forward pass
per rollout batch and no backward pass through the paired view.

\paragraph{Why the divergence requires a cap.}
Eq.~\eqref{eq:supp-logratio} also makes explicit a failure mode shared
by every answer-agnostic divergence objective. The paired-view
conditional is
held at $\pi_{\theta_{\mathrm{old}}}$, so
$c_{t} = \log \pi_{\theta_{\mathrm{old}}}(o_{t}\mid x^{\bar{v}}, q,
o_{<t})$ is a constant of the update, and
$d_{t} = c_{t} - \log \pi_{\theta}(o_{t}\mid x^{v}, q, o_{<t})$ depends
on $\theta$ only through the presented-view log-probability of a token
that the policy itself sampled. Hence
\begin{equation}
\nabla_{\theta}\, k(d_{t}) = -\big(e^{d_{t}} - 1\big)\,
\nabla_{\theta} \log \pi_{\theta}\big(o_{t}\mid x^{v}, q, o_{<t}\big),
\label{eq:supp-kgrad}
\end{equation}
and the ascent direction has two regimes, distinguished by the sign of
$d_{t}$. When $d_{t}<0$, the presented view already assigns the token
more mass than the paired view, and the update raises that mass further
with a multiplier $|e^{d_{t}}-1| < 1$. When $d_{t}>0$, the update
instead lowers the presented-view probability of the policy's own
sample, with a multiplier $e^{d_{t}}-1$ that grows without bound as
that probability vanishes. The second regime separates the two
view-conditioned distributions without making either a better predictor
of the verified answer. Applied repeatedly, it flattens the output
distribution and lengthens responses until the answer format itself is
abandoned. It nonetheless maximizes Eq.~\eqref{eq:div} of the main paper, which
references neither the verified answer nor the correctness of $o$, and
it arises for every objective of this form, including the masked-view
divergence of PAPO~\citep{papo2025}, whose released recipe adds entropy
regularizers on the two conditionals to counteract it. Both \method{}
and the PAPO baseline are trained with those regularizers disabled, so
that the comparison of Table~\ref{tab:mask} of the main paper isolates the view
against which the divergence is taken.

The per-token cap bounds the second regime but does not remove it.
Beyond $d_{t}\approx 2.61$ the capped term is constant in $\theta$ and
contributes no gradient, so the multiplier of this regime never exceeds
$e^{2.61}-1\approx 12.6$. Its aggregate strength across tokens remains
governed by $\lambda$, which is the quantity swept in Table~\ref{tab:lambda} of the
main paper. For $\lambda \le 0.02$ that sweep finds performance
insensitive to the weight, indicating that the outcome reward dominates
the divergence gradient that survives the cap, whereas at
$\lambda = 0.04$ the divergence prevails and the run exhibits the
signature predicted above, with rising output entropy, lengthening
responses, and falling reward (Figure~\ref{fig:collapse}). The same
signature appears, as a transient episode, for the masked-view
divergence of PAPO already at $\lambda=0.02$, where the paired view is
replaced by a corrupted copy of the presented one
(Section~\ref{app:dynamics}). The collapse is
therefore a property of the objective rather than an artifact of the
schedule. What keeps \method{} stable at its default weight is that the
first regime of Eq.~\eqref{eq:supp-kgrad} is anchored by a reward that
supervises the answer change the paired view induces.

\subsection{Software Stack and Hardware}
\label{app:stack}

Our implementation is built upon the official PAPO
codebase~\citep{papo2025}, whose training pipeline is adopted from the
EasyR1 framework~\citep{easyr1}, itself an extension of
verl~\citep{hybridflow}. The Qwen2.5-VL experiments use PyTorch 2.6.0
with CUDA 12.4, vLLM 0.8.4 for rollout generation, transformers
4.51.3, and FlashAttention 2.7.4. The Qwen3-VL-8B experiments require
a newer stack and use PyTorch 2.8.0 with CUDA 12.8, vLLM 0.11.0,
transformers 4.57.1, and FlashAttention 2.8.3. In both environments,
the policy is sharded with FSDP, rollouts are generated by vLLM with a
tensor-parallel degree of two, and optimization uses AdamW in bf16.
Trained models are evaluated with a LLaMA-Factory-based
pipeline~\citep{llamafactory} under the protocol of
Section~\ref{app:setup-details}. All models were trained on a single
node of eight NVIDIA L20 GPUs.

\subsection{Prompt Template}
\label{app:prompt-template}

All training and evaluation runs use the templates shown below. The
training template and the evaluation template for locally evaluated
models fix the response format, a think field followed by a boxed
answer, so that final answers can be parsed automatically and the
format term $r_{\mathrm{fmt}}$ of the reward is well defined. Both are shared by
all methods and all backbones, and the evaluation template is carried
over to the open-source models of Table~\ref{tab:sota} of the main paper and to the
fourteen external benchmarks, following PAPO-Eval~\citep{papo2025},
with only its answer hint adapted to the answer type of each benchmark,
a letter for the multiple-choice ones and Yes or No for POPE. The
proprietary models of Table~\ref{tab:sota} of the
main paper are queried through their public APIs and are not subject to
the format reward, so they receive a third template that requests the
answer letter alone, which makes their responses parsable without a
format constraint.

\begin{promptbox}[unbreakable]{Training template (appended to every question)}
\small
\{question with options A--D\}\\[4pt]
You first think through the reasoning process as an internal
monologue, enclosed within \texttt{<think>} \texttt{</think>} tags.
Then, choose the single best option from A, B, C, or D based strictly
on what is visible in the image, and output your final answer as
\texttt{\textbackslash boxed\{LETTER\}} where LETTER is exactly one
uppercase character among A, B, C, D.
\end{promptbox}

\begin{promptbox}[unbreakable]{Evaluation template (locally evaluated models)}
\small
\{question with options A--D\}\\
Answer with the letter of the correct option.\\[4pt]
You first think through the reasoning process as an internal
monologue, enclosed within \texttt{<think>} \texttt{</think>} tags.
Then, provide your final answer enclosed within
\texttt{\textbackslash boxed\{\}}.
\end{promptbox}

\begin{promptbox}[unbreakable]{Evaluation template (proprietary API models)}
\small
Answer the following question with exactly one uppercase letter: A,
B, C, or D. Do not include reasoning, explanation, punctuation, or
any other text.\\[4pt]
Question: \{question\}\\
Choices:\\
A. \{option A\}\quad B. \{option B\}\quad C. \{option C\}\quad
D. \{option D\}\\
Your answer:
\end{promptbox}

\subsection{Relation to Credit Reallocation and Perturbation-Based
Objectives}
\label{app:relation}

Section~\ref{sec:prelim} of the main paper and Corollary~\ref{cor:singly} imply two
consequences that we make explicit.
First, methods that reallocate policy-gradient credit toward visually
dependent tokens~\citep{vppo2026,pgpo2026,vgpo2026} redistribute the
learning signal within a response but leave the reward unchanged, and
therefore still optimize within the reward-equivalent class containing
image-blind policies whenever $\Gamma(\mathcal{D})=0$. Second,
perturbation-based objectives contrast the presented image with a
corrupted copy of itself. Whether that copy replaces the presented image or
serves only as a second input, it is an answer-preserving perturbation in the
sense of Corollary~\ref{cor:singly}, so the induced distribution remains
singly labelled, $\Gamma$ remains $0$, and visual reliance
remains unidentifiable at the reward level.
PAPO~\citep{papo2025} maximizes the same
per-token divergence as Eq.~\eqref{eq:div} of the main paper against a masked copy: its
divergence term rewards any reaction to the corruption, and the
answer-preserving reward cannot specify which reaction is correct. In
contrast, the paired view of \method{} depicts a second photorealistic
state of the scene whose verified answer differs, aligning the view
change with an answer change that the reward itself supervises.
Table~\ref{tab:mask} of the main paper isolates this difference empirically.

\section{Additional Experimental Results}
\label{app:exp}

\subsection{Probe Protocol and Additional Observations}
\label{app:probe}

This section documents the probe protocol behind Figure~\ref{fig:gap} of the main
paper, together with the measurements that the same probe produced.
Apart from the protocol itself and the replication on two further
models to which the introduction points, these measurements are
supplementary in the strict sense that no claim of the main paper
depends on them. We report them because they describe how the
language prior and the visual evidence interact inside a frozen policy,
and because that description bears on the two levels of \method{}, as
we note at the end of the section.

\paragraph{Probe protocol.}
The probe scores the four answer options of a pair under three
conditions: the factual view, the counterfactual view, and a text-only
condition that withholds the image together with the image-directed
instruction. Each option is appended to the prompt and scored by its
teacher-forced log-likelihood. The options are answer letters of equal
token length, so a softmax over the four log-likelihoods yields a
distribution over the options, and its argmax is the decision of the
model under that condition. We write $p_{\mathrm{text}}(\cdot)$ for
this distribution under the text-only condition, which is the estimate
of the language prior used in Figure~\ref{fig:gap} of the main paper. We probe
Qwen2.5-VL-7B~\citep{qwen25vl}, DeepEyes-7B~\citep{deepeyes}, and
Thyme-RL-7B~\citep{thyme} on the $1{,}293$ pairs of the \bench{} test
split, presented in the released option
ordering, whose answer letters are permuted independently per pair
(Section~\ref{app:stats}). The textual input is identical within a
pair, so a within-pair difference isolates the visual substitution.
Three properties separate this protocol from the evaluation protocol of
Section~\ref{app:setup-details}: it elicits an answer letter directly
instead of a chain of thought, it scores that letter deterministically
instead of sampling eight responses per query at temperature $1.0$, and
it presents the image without the $768\times768$ pixel cap applied
there. Absolute accuracies are therefore not comparable across the two
protocols, and all comparisons below are made within the probe.

\begin{figure}[t]
  \centering
  \includegraphics[width=\columnwidth]{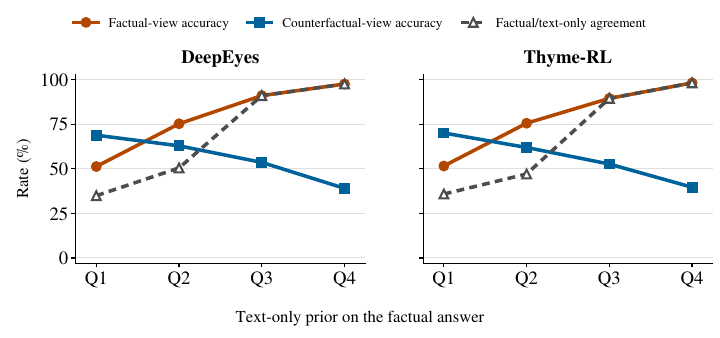}
  \caption{Prior-strength analysis for DeepEyes-7B and Thyme-RL-7B. For
  each model, the test pairs
  are grouped into model-wise quartiles (Q1 weakest to Q4 strongest) of
  $p_{\mathrm{text}}(a^{f})$.
  Both models reproduce the same pattern: factual accuracy and factual/text-only
  decision agreement rise with prior strength, while counterfactual accuracy
  falls.}
  \label{fig:gap-other-models}
\end{figure}

\paragraph{Observation 1: accuracy under both views tracks the strength
of the language prior.}
Counterfactual substitution reduces the accuracy of Qwen2.5-VL from
$79.4\%$ to $57.0\%$, with DeepEyes and Thyme-RL falling by a
comparable margin, and just under three quarters of the resulting
errors fall on the prior-consistent option. The text-only
condition attributes both effects to the prior. Since the constructed
factual answer is the text-only argmax for only about three fifths of
the pairs, we group the pairs by each model's own
$p_{\mathrm{text}}(a^{f})$, its prior support for the factual answer,
rather than treating that answer as a universal prior. From the weakest
to the strongest quartile, factual
accuracy for Qwen2.5-VL rises from $50.6\%$ to $98.1\%$ while
counterfactual accuracy falls from $68.2\%$ to $41.5\%$ (Figure~\ref{fig:gap} of
the main paper), and DeepEyes and Thyme-RL trace the same two curves
(Figure~\ref{fig:gap-other-models}). The relationship holds within each
semantic category as well. The two accuracies are two readings of one
dependence: under either view, accuracy follows whether the answer
verified for that view coincides with the model's own prior. In the
weakest quartile, where the text-only argmax falls on the
counterfactual answer for close to half of the pairs, counterfactual
accuracy is the higher of the two. A correct answer on prior-consistent
data therefore carries no evidence of visual grounding, which is the
confound formalized in Section~\ref{sec:prelim} of the main paper.

\begin{figure}[t]
  \centering
  \includegraphics[width=\columnwidth]{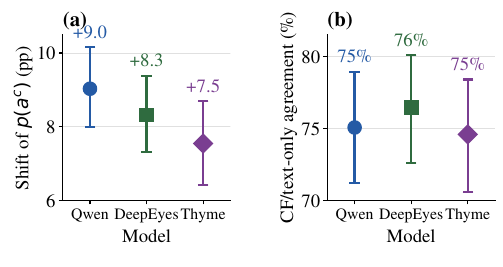}
  \caption{Paired-view substitution analysis on the hard
  failures of the three probed models. (a) Mean shift in the probability
  assigned to the counterfactual answer when the factual view is
  replaced by its counterfactual counterpart, with pair-bootstrap $95\%$
  confidence intervals. (b) Fraction of counterfactual-view decisions
  that exactly match the corresponding text-only decision.}
  \label{fig:paired-view-sensitivity}
\end{figure}

\paragraph{Observation 2: paired-view substitution moves the output
distribution more often than it moves the decision.}
The counterfactual failures are not a case of the substitution going
unregistered.
Replacing the factual view by its counterfactual counterpart raises the
probability assigned to the counterfactual answer by about $43$ points
on average over all pairs. Because the comparison exchanges the entire
image, this quantity measures sensitivity to the difference between the
paired views rather than to the targeted edit alone. On the hard
failures, that is, the pairs answered correctly under the factual view
and incorrectly under the counterfactual view, the same substitution still
raises that probability, by margins whose pair-bootstrap $95\%$
confidence intervals exclude zero
(Figure~\ref{fig:paired-view-sensitivity}a). The response on these
failures follows an anchoring pattern, reported here for Qwen2.5-VL and
reproduced by the other two models: the mean probability of the prior
answer is $0.67$ under the text-only condition, rises to $0.87$ under
the factual view, and declines to $0.67$ under the counterfactual view.
Consistent with that decline, about three quarters of the
counterfactual decisions on these failures coincide with the
corresponding text-only decision
(Figure~\ref{fig:paired-view-sensitivity}b), and the agreement rate
rises to roughly $95\%$ on the failures whose output distribution moves least
under the substitution, which are also the failures with the strongest
text-only priors. The anchoring is a statement about means rather than
about individual samples, but its direction is the same for the three
models. Taken together, these measurements indicate that the policy
responds to the difference between the paired views without that
response propagating to the decision.

\paragraph{Bearing on \method{}.}
The two observations bear on the two levels of \method{} separately.
Observation~1 extends the argument of the introduction, that
single-view outcome supervision cannot separate evidence-grounded
reasoning from prior-following, to three models and five semantic
categories. It is that separation which mixed-view
outcome supervision is designed to supply: once a question carries two
views with different verified answers and both are sampled, no single
answer is correct under both, and the outcome reward alone identifies
visual reliance (Proposition~\ref{prop:ident} of the main paper). Observation~2 concerns the second level. The view
sensitivity that the cross-view perceptual divergence enlarges is
already present in the frozen policy but does not propagate to the
decision, so the divergence term acts on an existing signal rather than
one it must create. That sensitivity is also answer-agnostic on its own, which is
why the divergence is anchored to the view-specific reward, and why
adding it to single-view training recovers only a small part of the
counterfactual gain (Table~\ref{tab:arms} of the main paper).

\subsection{Data Split, Hyperparameters, and Protocols}
\label{app:setup-details}

\paragraph{Dataset split.}
We reserve $20\%$ of the \bench{} pairs ($1{,}293$ of $6{,}468$) for
testing, stratified by
category to preserve the category proportions of the full benchmark.
No pair is shared between the two splits.

\paragraph{Training hyperparameters.}
All backbones share a single setting, with a group size of $G=5$, a
rollout batch of $256$ prompts, a mini-batch of $128$, a sampling
temperature of $1.0$, a maximum response length of $2{,}048$ tokens, a
learning rate of $1\times10^{-6}$, clipping ranges of $(0.2, 0.3)$, and
a reference-KL coefficient of $\beta=0.01$. Every run performs $200$
optimization steps on eight L20 GPUs of a single node, and we report the
final checkpoint throughout. Table~\ref{tab:hparams} lists the hyperparameters of the optimizer,
the RL process, and evaluation.

\begin{table}[t]
\centering
\small
\setlength{\tabcolsep}{1mm}
\begin{tabular}{@{}ll@{}}
\toprule
\textbf{Hyperparameter} & \textbf{Value} \\
\midrule
\multicolumn{2}{l}{\textit{General Training}} \\
Optimizer & AdamW \\
Learning Rate & $1\times10^{-6}$ \\
Optimization Steps & $200$ (5 epochs at $w{=}0.5$) \\
Reported Checkpoint & Final step \\
\midrule
\multicolumn{2}{l}{\textit{RL Process}} \\
Rollout Batch Size & $256$ prompts \\
Mini-Batch Size & $128$ \\
Rollouts per Prompt ($G$) & $5$ \\
Rollout Temperature & $1.0$ \\
Max Response Length & $2{,}048$ \\
Clip Range & $(0.2,\,0.3)$ \\
Reference-KL Coefficient ($\beta$) & $0.01$ \\
Reward Signal & $0.9\,r_{\mathrm{acc}} + 0.1\,r_{\mathrm{fmt}}$ \\
\midrule
\multicolumn{2}{l}{\textit{\method{} Specific}} \\
Mixture Weight ($w$) & $0.5$ \\
Divergence Weight ($\lambda$) & $0.02$ \\
KL Estimator & Non-negative $k(d_{t})$ \\
Log-Ratio Clamp / Per-Token Cap & $[-20, 20]$ / $10$ \\
\midrule
\multicolumn{2}{l}{\textit{Evaluation Generation}} \\
Temperature & $1.0$ \\
Samples per Query & $8$ (avg@8) \\
Answer Scoring & Boxed field, exact match \\
\bottomrule
\end{tabular}
\caption{Key hyperparameters for training and evaluation, shared by all
three backbones.}
\label{tab:hparams}
\end{table}

\paragraph{Evaluation protocols.}
Trained models are evaluated locally with a single fixed pipeline that
draws eight samples per query at temperature $1.0$, extracts the answer
from the boxed field, and scores it by exact match. The open-source
models of Table~\ref{tab:sota} of the main paper are evaluated with the same pipeline
under the same settings, so their entries coincide with the
corresponding base rows of Table~\ref{tab:main} of the main paper. The proprietary
models are queried through their public
APIs with greedy decoding and a single sample per item, so their
absolute numbers are not directly comparable with the sampled averages
of the remaining rows. Every model, local or API, sees the four options
in the single ordering fixed by the released benchmark, without any
further permutation at evaluation time, because the per-pair letter
permutation already balances the answer positions at the dataset level.
The fourteen external benchmarks are grouped into
multimodal mathematical reasoning (Geo3k, MathVista, We-Math, MMK12, and
MathVerse), vision-dependent multimodal reasoning (LogicVista,
SuperCLEVR Counting, MMMU-Pro, and MathVerse$_{V}$), and general
multimodal reasoning (A-OKVQA, MMStar, MMBench, POPE, and CVBench), and
are adopted from PAPO-Eval~\citep{papo2025}, whose filtered subsets
enable exact match verification without reliance on LLM-as-a-judge. On
these benchmarks, POPE and CVBench are reported as the average over
their subsets weighted by subset size, and the per-benchmark results are
given in Table~\ref{tab:general-full} for Qwen2.5-VL-7B and in
Table~\ref{tab:general-full-qwen3} for Qwen3-VL-8B.

\paragraph{Reward composition.}
The outcome reward is the weighted sum
$0.9\,r_{\mathrm{acc}} + 0.1\,r_{\mathrm{fmt}}$ of two binary terms,
where $r_{\mathrm{fmt}}$ checks that the response encloses its
reasoning in a think field and its answer in a boxed field. The format
term rises from $0.654$ to $1.000$ within the first twenty steps and
remains at that value, so for the remainder of training the reward is an affine
transform of the binary correctness reward. The group-relative
advantage of Eq.~\eqref{eq:grpo-adv} of the main paper is invariant to such a transform,
which is why Section~\ref{sec:prelim} of the main paper treats the reward as binary
without loss of generality.

\subsection{Complete Results on External Benchmarks}
\label{app:external}

Table~\ref{tab:general-full} reports the per-benchmark results on the
fourteen external benchmarks for Qwen2.5-VL-7B, whose group averages are
summarized in Table~\ref{tab:general} of the main paper, and
Table~\ref{tab:general-full-qwen3} reports the corresponding
measurements for Qwen3-VL-8B. On Qwen2.5-VL-7B, \method{} attains the
best result on twelve of the fourteen benchmarks. On Qwen3-VL-8B it
attains the best result on ten of the thirteen benchmarks available for
those runs, and the group ordering of the gains is preserved across the
two backbones, largest on the vision-dependent group ($+6.64$ over GRPO,
against $+4.32$ on Qwen2.5-VL-7B) and smallest on the general group
($+1.87$, against $+0.77$). The out-of-distribution transfer therefore
reproduces across two model generations, with an overall margin over
GRPO of $+2.80$ on Qwen2.5-VL-7B and $+3.06$ on Qwen3-VL-8B, although
the two overall figures average over different benchmark sets and are
not directly comparable. The gains within a group are not uniform. On
Qwen3-VL-8B the general group is driven by CVBench and MMBench while
MMStar and A-OKVQA fall below GRPO, and the vision-dependent gain is
dominated by MathVerse$_{V}$, the only benchmark of that group on which
GRPO falls below the base model and \method{} does not.

\begin{table}[t]
\centering
\small
\setlength{\tabcolsep}{1mm}
\begin{tabular}{lccccc}
\toprule
\textbf{Benchmark} & \textbf{Base} & \textbf{GRPO} & \textbf{PAPO} & \method{} & $\Delta$ \\
\midrule
\multicolumn{6}{l}{\textit{Multimodal mathematical reasoning}} \\
Geo3k & 36.40 & 36.21 & 38.14 & \textbf{38.98} & +2.58 (+2.77) \\
MathVista & 64.16 & 65.28 & 66.53 & \textbf{67.74} & +3.58 (+2.46) \\
We-Math & 46.10 & 58.09 & 61.14 & \textbf{62.73} & +16.63 (+4.64) \\
MMK12 & 43.13 & 47.66 & 50.59 & \textbf{51.02} & +7.89 (+3.36) \\
MathVerse & 39.20 & 52.56 & 57.07 & \textbf{57.32} & +18.12 (+4.76) \\
\quad Average & 45.80 & 51.96 & 54.69 & \textbf{55.56} & +9.76 (+3.60) \\
\midrule
\multicolumn{6}{l}{\textit{Vision-dependent multimodal reasoning}} \\
LogicVista & 42.25 & 44.10 & 43.46 & \textbf{45.16} & +2.91 (+1.06) \\
Counting & 65.12 & 74.00 & \textbf{83.12} & 80.81 & +15.69 (+6.81) \\
MMMU-Pro & 25.42 & 26.83 & 27.54 & \textbf{31.62} & +6.20 (+4.79) \\
MathVerse$_{V}$ & 33.85 & 48.04 & 52.57 & \textbf{52.66} & +18.81 (+4.62) \\
\quad Average & 41.66 & 48.24 & 51.67 & \textbf{52.56} & +10.90 (+4.32) \\
\midrule
\multicolumn{6}{l}{\textit{General multimodal reasoning}} \\
A-OKVQA & 82.70 & 86.59 & \textbf{86.99} & 86.86 & +4.16 (+0.27) \\
MMStar & 60.16 & 62.69 & 62.92 & \textbf{63.51} & +3.35 (+0.82) \\
MMBench & 84.28 & 85.54 & 85.69 & \textbf{85.80} & +1.52 (+0.26) \\
POPE & 85.08 & 84.67 & 85.29 & \textbf{86.06} & +0.98 (+1.39) \\
CVBench & 74.19 & 77.27 & 78.31 & \textbf{78.39} & +4.20 (+1.12) \\
\quad Average & 77.28 & 79.35 & 79.84 & \textbf{80.12} & +2.84 (+0.77) \\
\midrule
\textbf{Overall} & 55.86 & 60.68 & 62.81 & \textbf{63.48} & +7.62 (+2.80) \\
\bottomrule
\end{tabular}
\caption{Per-benchmark results on the fourteen external benchmarks
(Qwen2.5-VL-7B).
$\Delta$ reports \method{}$-$Base, with \method{}$-$GRPO in
parentheses. Best per row in bold.}
\label{tab:general-full}
\end{table}

\begin{table}[t]
\centering
\small
\setlength{\tabcolsep}{1mm}
\begin{tabular}{lccccc}
\toprule
\textbf{Benchmark} & \textbf{Base} & \textbf{GRPO} & \textbf{PAPO} & \method{} & $\Delta$ \\
\midrule
\multicolumn{6}{l}{\textit{Multimodal mathematical reasoning}} \\
Geo3k & 31.01 & 38.12 & \textbf{39.54} & 39.29 & +8.28 (+1.17) \\
MathVista & 53.65 & 60.32 & 60.50 & \textbf{61.65} & +8.00 (+1.33) \\
We-Math & 42.13 & 51.88 & 54.91 & \textbf{55.38} & +13.25 (+3.50) \\
MMK12 & 19.71 & 23.60 & 24.31 & \textbf{24.87} & +5.16 (+1.27) \\
MathVerse & 35.90 & 44.17 & 46.42 & \textbf{47.36} & +11.46 (+3.19) \\
\quad Average & 36.48 & 43.62 & 45.14 & \textbf{45.71} & +9.23 (+2.09) \\
\midrule
\multicolumn{6}{l}{\textit{Vision-dependent multimodal reasoning}} \\
LogicVista & 26.06 & 32.35 & 32.69 & \textbf{34.42} & +8.36 (+2.07) \\
Counting & 85.94 & 91.06 & 91.50 & \textbf{91.94} & +6.00 (+0.88) \\
MMMU-Pro & -- & -- & -- & -- & -- \\
MathVerse$_{V}$ & 33.24 & 27.06 & 29.95 & \textbf{44.02} & +10.78 (+16.96) \\
\quad Average$^{\dagger}$ & 48.41 & 50.16 & 51.38 & \textbf{56.79} & +8.38 (+6.64) \\
\midrule
\multicolumn{6}{l}{\textit{General multimodal reasoning}} \\
A-OKVQA & 84.15 & \textbf{88.37} & 87.24 & 86.57 & +2.42 ($-$1.80) \\
MMStar & 56.11 & 69.35 & \textbf{70.01} & 66.20 & +10.09 ($-$3.15) \\
MMBench & 84.67 & 85.58 & 86.00 & \textbf{88.07} & +3.40 (+2.49) \\
POPE & 87.28 & 86.13 & 85.93 & \textbf{87.83} & +0.55 (+1.69) \\
CVBench & 76.14 & 75.28 & 75.98 & \textbf{85.40} & +9.26 (+10.12) \\
\quad Average & 77.67 & 80.94 & 81.03 & \textbf{82.81} & +5.14 (+1.87) \\
\midrule
\textbf{Overall}$^{\dagger}$ & 55.08 & 59.48 & 60.38 & \textbf{62.54} & +7.46 (+3.06) \\
\bottomrule
\end{tabular}
\caption{Per-benchmark results on the external benchmarks for
Qwen3-VL-8B. PAPO is the
masked-view baseline at its default divergence weight $\lambda=0.02$.
$\Delta$ reports \method{}$-$Base, with \method{}$-$GRPO in parentheses.
Best per row in bold. MMMU-Pro is unavailable for these runs, so the
averages marked $\dagger$ span the remaining thirteen benchmarks and are
not comparable with the fourteen-benchmark averages of
Table~\ref{tab:general-full}.}
\label{tab:general-full-qwen3}
\end{table}

\subsection{Descriptions of the External Benchmarks}
\label{app:benchmarks}

For completeness, we briefly describe the fourteen external
benchmarks, grouped as in Table~\ref{tab:general} of the main paper. All of them are
used through the filtered subsets of PAPO-Eval~\citep{papo2025},
which admit exact-match scoring.

\paragraph{Multimodal mathematical reasoning.}
\begin{itemize}
\item \emph{Geo3k}~\citep{geo3k2021} contains high-school geometry
problems whose diagrams carry dense formal-language annotations,
demanding symbolic reasoning over geometric primitives.
\item \emph{MathVista}~\citep{mathvista2024} assembles mathematical
question answering over diverse visual contexts from twenty-eight
existing datasets and three newly collected ones.
\item \emph{We-Math}~\citep{wemath2024} decomposes visual mathematics
problems into atomic knowledge concepts to test whether solutions
generalize across concept combinations rather than being memorized.
\item \emph{MMK12}~\citep{mmeureka2025} evaluates K-12 multimodal
reasoning with multiple-choice questions drawn evenly from
mathematics, physics, chemistry, and biology.
\item \emph{MathVerse}~\citep{mathverse2024} reformulates each
problem into versions that progressively move information from the
text into the diagram, so that the later versions cannot be solved
without the diagram.
\end{itemize}

\paragraph{Vision-dependent multimodal reasoning.}
\begin{itemize}
\item \emph{LogicVista}~\citep{logicvista2024} poses multiple-choice
logical-reasoning problems in visual contexts, each annotated with an
explanation.
\item \emph{SuperCLEVR Counting}~\citep{superclevr2023} consists of
counting queries over synthetic scenes whose visual complexity and
concept distribution are controlled for robustness analysis.
\item \emph{MMMU-Pro}~\citep{mmmupro2024} revises MMMU by removing
items answerable from the text alone and enlarging the option sets,
so that the remaining items require the image.
\item \emph{MathVerse$_{V}$} denotes the vision-dependent subset of
MathVerse~\citep{mathverse2024}, in which the diagram carries
information that the accompanying text does not duplicate.
\end{itemize}

\paragraph{General multimodal reasoning.}
\begin{itemize}
\item \emph{A-OKVQA}~\citep{aokvqa2022} asks questions whose answers
require commonsense and world knowledge beyond what the scene
directly depicts.
\item \emph{MMStar}~\citep{mmstar2024} selects items whose answers
demonstrably require the image, addressing the text-based shortcuts
present in earlier evaluation suites.
\item \emph{MMBench}~\citep{mmbench2024} covers a broad hierarchy of
perception and reasoning abilities and verifies choices with a
circular evaluation over permuted options.
\item \emph{POPE}~\citep{pope2023} probes object hallucination with
polling-based yes-or-no questions about object presence.
\item \emph{CVBench}~\citep{cvbench2024} repurposes classic vision
annotations into questions on spatial relations, counts, depth order,
and relative distance.
\end{itemize}

\subsection{Prior-Consistent Selection of Frontier Models}
\label{app:hallu}

Table~\ref{tab:hallu} records where the counterfactual predictions
behind Table~\ref{tab:sota} of the main paper fall. For every model of that table
and on the same items, it reports the fraction of counterfactual
predictions that select the factual answer, the option favored by the
language prior. Because the answer letters are permuted per pair, a
model choosing uniformly among the four
options would select that answer $25\%$ of the time.

\paragraph{Errors concentrate on the prior-consistent option.}
The rate of Table~\ref{tab:hallu} counts every prediction and is
therefore bounded by the error rate of the model, so it is read
together with the accuracies of Table~\ref{tab:sota} of the main paper. Taken
together, the two tables place between $69\%$ and $83\%$ of the
counterfactual errors of every model except Qwen2.5-VL-3B on the
factual answer, against the $33\%$ that an error spread uniformly over
the three incorrect options would give. The concentration does not
weaken at the top of the roster: GPT-5.5, the most accurate model of
Table~\ref{tab:sota} of the main paper, places about three quarters of its errors
there, within the range spanned by the models it outperforms. What
distinguishes the models on this measure is how often they err rather
than where the errors fall, which is the sense in which the errors
across models fall disproportionately on the prior-consistent option
(Section~\ref{sec:exp-main} of the main paper). Qwen2.5-VL-3B is the single
exception, at $49\%$, and it is also the least accurate model of the
table, so its errors are the most dispersed.

\paragraph{Test-time reasoning does not change where the errors fall.}
The three open-source reasoning models of Table~\ref{tab:hallu} fall
within a few points of the non-reasoning Qwen2.5-VL-7B on this
measure, and the proprietary reasoning models fall within a few points
of GPT-4.1, so eliciting a chain of thought does not redirect the
errors. The human baseline of Section~\ref{app:human} is the only
reader that departs from this pattern: its annotators err on a small
fraction of the items, and they place a smaller share of those errors
on the factual answer than any model of the table except
Qwen2.5-VL-3B.

\begin{table}[t]
\centering
\small
\setlength{\tabcolsep}{1mm}
\begin{tabular}{@{}lcccccc@{}}
\toprule
\textbf{Model}
& \textbf{Count.} & \textbf{Dete.} & \textbf{OCR}
& \textbf{Pos.} & \textbf{Shape} & \textbf{Avg.} \\
\midrule
Human Baseline
& 7.78 & 3.82 & 1.90 & 5.97 & 4.41 & 4.64 \\
\midrule
\multicolumn{7}{l}{\textit{Non-Reasoning Models}} \\
GPT-4.1
& \underline{40.56} & \textbf{24.71} & \textbf{11.43} & \textbf{36.94} & \textbf{20.34} & \textbf{26.30} \\
Qwen2.5-VL-3B
& \textbf{33.82} & \underline{29.52} & 14.05 & \underline{38.15} & \underline{29.87} & \underline{29.48} \\
Qwen2.5-VL-7B
& 48.26 & 38.16 & 18.75 & 44.54 & 38.81 & 37.89 \\
Qwen2.5-VL-32B
& 45.32 & 36.47 & \underline{13.60} & 47.22 & 47.55 & 39.93 \\
Qwen2.5-VL-72B
& 40.94 & 36.30 & 17.54 & 43.06 & 45.10 & 38.20 \\
\midrule
\multicolumn{7}{l}{\textit{Reasoning Models}} \\
GPT-5.5
& \textbf{27.78} & \textbf{24.12} & \textbf{3.81} & \textbf{27.24} & \textbf{24.07} & \textbf{21.96} \\
GPT-5.1
& \underline{28.89} & 33.53 & 12.86 & \underline{37.31} & 31.19 & 29.78 \\
o4-mini
& 35.56 & \underline{27.65} & \underline{10.00} & 42.54 & \underline{25.42} & \underline{28.46} \\
Thyme-RL
& 45.49 & 41.36 & 15.60 & 43.05 & 36.91 & 37.08 \\
MiMo-VL-RL2508
& 49.10 & 39.74 & 15.65 & 44.40 & 38.39 & 37.79 \\
DeepEyes
& 47.08 & 43.09 & 16.01 & 44.82 & 38.98 & 38.67 \\
\bottomrule
\end{tabular}
\caption{Prior-consistent selection rate ($\downarrow$) of frontier
VLMs and of the human baseline under the
counterfactual view, that is, the fraction of
counterfactual predictions that fall on the factual answer, on the same
items and for the same model roster as Table~\ref{tab:sota} of the main paper. A
uniform choice among the four options would yield $25.00$. Bold and
underlined numbers indicate the best and second-best results within each
block of models.}
\label{tab:hallu}
\end{table}

\subsection{Training Dynamics and Stability}
\label{app:dynamics}

\begin{figure}[t]
  \centering
  \includegraphics[width=\linewidth]{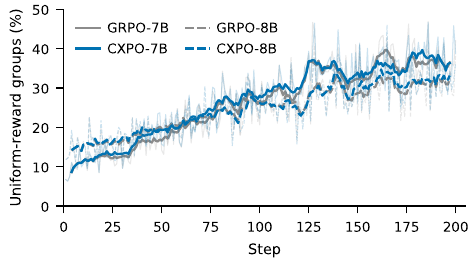}
  \caption{Lower bound on the fraction of rollout groups that receive a
  uniform reward and therefore contribute zero group-relative
  advantage. For a query whose rollouts are correct with probability
  $p$, that fraction is $p^{G}+(1-p)^{G}$, and both terms are convex in
  $p$, so the logged batch-mean accuracy bounds it from below. The
  bound rises through training for both methods and both backbones,
  indicating that the reward-derived signal weakens over the interval
  in which \method{} keeps improving.}
  \label{fig:uniform}
\end{figure}

\paragraph{Uniform-reward groups.}
Figure~\ref{fig:uniform} substantiates the claim of
Section~\ref{sec:exp-main} of the main paper that reward saturation progressively
empties the reward-derived learning signal. A rollout group contributes no
group-relative advantage whenever all $G$ of its responses receive the
same reward. Treating the responses within a group as independent draws
with success probability $p$, that event has probability
$p^{G}+(1-p)^{G}$,
which is convex in $p$, so Jensen's inequality applied to the logged
batch-mean accuracy lower-bounds the fraction of such groups. The bound
rises from below $12\%$ at the first step to above $36\%$ at the last,
for both methods and both backbones.

\paragraph{Compute-matched comparison with GRPO.}
\method{} spends more compute per step than GRPO, so we also compare
the two at an equal budget rather than at an equal number of steps. By
the median step times of Table~\ref{tab:cost}, and equally by the
end-to-end totals of Table~\ref{tab:wallclock}, which include the
validation and checkpointing shared by both, the full $200$-step GRPO
run on Qwen2.5-VL-7B is exhausted before step $165$ of the \method{}
run, and the validation curve of Figure~\ref{fig:dynamics}(b) of the main paper already
places \method{} above the final accuracy of GRPO by that point.
Extending the comparison to the whole run does not change the reading.
GRPO peaks around step $120$ and PAPO around step $140$ and both
decline thereafter, so neither reaches at any step the accuracy that
\method{} attains at its last one, which is also the best of its own
run.

\begin{figure}[t]
  \centering
  \includegraphics[width=\linewidth]{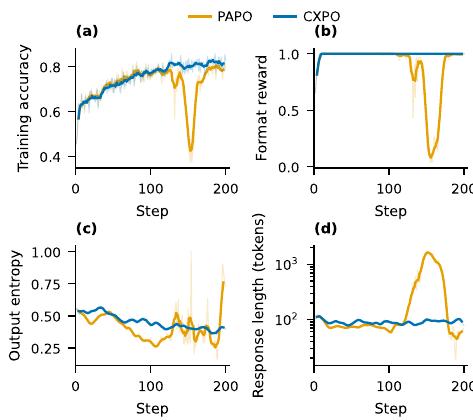}
  \caption{Training curves of PAPO and \method{} at the same divergence
  weight $\lambda=0.02$ on Qwen2.5-VL-7B. (a) Training accuracy.
  (b) Format reward. (c) Output entropy. (d) Mean response length, on a
  logarithmic axis.}
  \label{fig:papo-instability}
\end{figure}

\paragraph{Degeneration under the masked-view divergence.}
At its optimal weight $\lambda=0.02$, PAPO passes through a degenerate
episode around step $150$ that \method{} does not exhibit at the same
weight (Figure~\ref{fig:papo-instability}). The format reward collapses, the
mean response length grows by more than an order of magnitude, and the
training accuracy falls to less than half its pre-episode level, after
which the run recovers and ends at a comparable reward.
This is the failure mode anticipated in Section~\ref{sec:div} of the main paper. The
masked view carries the same verified answer as the presented view, so
the divergence term rewards any reaction to the corruption, including
reactions that abandon the answer format altogether, and the
answer-preserving reward cannot specify which reaction is correct.
Under the intact paired view the separation that the divergence
encourages coincides with an answer change that the view-specific
reward supervises, and the same weight leaves the run stable
throughout. The PAPO numbers of Table~\ref{tab:main} of the main paper are taken
from the final checkpoint, after the recovery.

\paragraph{Budget of the mixture-ratio ablation.}
The counterfactual weight $w$ changes the number of view instances per
epoch, so we hold the number of optimization steps rather than the
number of epochs fixed. Each pair contributes its factual view, its
counterfactual view, or both, and the minority view is subsampled
symmetrically, giving $5{,}175$, $6{,}900$, $10{,}350$, $6{,}900$, and
$5{,}175$ instances for $w \in \{0, 0.25, 0.5, 0.75, 1\}$. Every run is
capped at $200$ optimization steps, which each of them reaches, so all
ten runs of Figure~\ref{fig:ratio} of the main paper receive the same number of
updates while traversing their training sets a correspondingly
different number of times.
Table~\ref{tab:ratio-full} reports the complete results of the
mixture-ratio ablation summarized in Figure~\ref{fig:ratio} of the main paper. At every
ratio, \method{} improves over GRPO on all three metrics.

\begin{table}[t]
\centering
\small
\setlength{\tabcolsep}{1mm}
\begin{tabular}{clccc}
\toprule
$\boldsymbol{w}$ & \textbf{Method} & \textbf{Factual} & \textbf{Counterfactual} & \textbf{Avg.} \\
\midrule
\multicolumn{2}{l}{Base model} & 74.64 & 45.36 & 60.00 \\
\midrule
\multirow{2}{*}{0} & GRPO & 86.19 & 50.12 & 68.16 \\
& \method{} & 86.79 & 51.62 & 69.21 \\
\midrule
\multirow{2}{*}{0.25} & GRPO & 84.16 & 62.57 & 73.37 \\
& \method{} & 84.38 & 66.29 & 75.34 \\
\midrule
\multirow{2}{*}{0.5} & GRPO & 79.92 & 72.36 & 76.14 \\
& \method{} & 81.25 & 74.75 & 78.00 \\
\midrule
\multirow{2}{*}{0.75} & GRPO & 74.49 & 77.80 & 76.15 \\
& \method{} & 74.68 & 79.99 & 77.34 \\
\midrule
\multirow{2}{*}{1} & GRPO & 60.46 & 81.92 & 71.19 \\
& \method{} & 62.34 & 82.79 & 72.57 \\
\bottomrule
\end{tabular}
\caption{Complete results of the mixture-ratio ablation on
Qwen2.5-VL-7B, where $w$ denotes the counterfactual weight of
Eq.~\eqref{eq:mixture} of the main paper.}
\label{tab:ratio-full}
\end{table}

\begin{figure}[t]
  \centering
  \includegraphics[width=\linewidth]{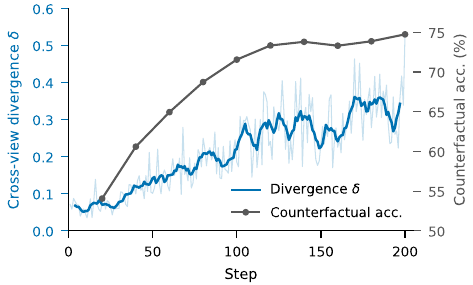}
  \caption{Growth of the cross-view perceptual divergence during
  \method{} training ($\lambda=0.02$, Qwen2.5-VL-7B). The estimated
  divergence $\delta$ widens throughout training, and the
  counterfactual accuracy on the test split (right axis) continues to
  improve after the training reward saturates.}
  \label{fig:delta}
\end{figure}

\begin{figure}[t]
  \centering
  \includegraphics[width=\linewidth]{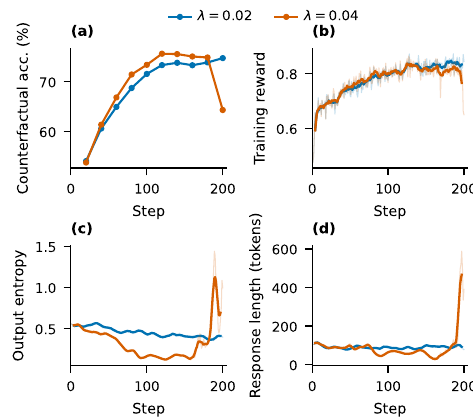}
  \caption{Collapse signature at $\lambda=0.04$ on Qwen2.5-VL-7B,
  compared with the default $\lambda=0.02$. (a) Counterfactual accuracy
  on the test split. (b) Training reward. (c) Output entropy. (d) Mean
  response length.}
  \label{fig:collapse}
\end{figure}

\paragraph{Divergence weight.}
Figure~\ref{fig:delta} tracks the estimated cross-view divergence of
\method{} over training, and Figure~\ref{fig:collapse} details the
degenerate run at $\lambda=0.04$ from the sweep of
Table~\ref{tab:lambda} of the main paper.

\subsection{Analysis of Computational Overhead}
\label{app:cost}

This section quantifies the cost of the extra paired-view forward
pass required by the cross-view perceptual divergence.
Table~\ref{tab:cost} reports the per-step timings of the three
trained methods on eight L20 GPUs. Both \method{} and PAPO evaluate a
second view per rollout batch, and that forward pass is the dominant
part of their overhead over GRPO. \method{} adds no
backward pass through the paired view, and its paired-view
log-probabilities are computed once per rollout batch and reused across
mini-batch steps. The larger overhead of PAPO on Qwen2.5-VL-7B is not
attributable to its divergence term, whose cost matches ours, but to
the degenerate episode described in Section~\ref{app:dynamics}, during
which its median step time rises from $177.7$ to $242.0$ seconds.

\begin{table}[t]
\centering
\small
\setlength{\tabcolsep}{1mm}
\begin{tabular}{@{}llccc@{}}
\toprule
\textbf{Model} & \textbf{Method} & \textbf{Step (s)} & \textbf{Paired view (s)} & \textbf{Overhead} \\
\midrule
\multirow{3}{*}{Qwen2.5-VL-7B}
& GRPO & 136.8 & -- & -- \\
& PAPO & 181.3 & 25.6 & $+32.6\%$ \\
& \method{} & 168.5 & 25.5 & $+23.2\%$ \\
\midrule
\multirow{3}{*}{Qwen3-VL-8B}
& GRPO & 260.8 & -- & -- \\
& PAPO & 316.8 & 51.0 & $+21.4\%$ \\
& \method{} & 307.8 & 51.4 & $+18.0\%$ \\
\bottomrule
\end{tabular}
\caption{Per-step training cost on eight L20 GPUs, measured as the
median over the $200$ steps of each run. The paired-view column is the
extra forward pass required by the divergence term.}
\label{tab:cost}
\end{table}

Beyond the per-step timings, Table~\ref{tab:wallclock} reports the
end-to-end wall-clock time and the peak per-GPU allocated memory of the
same six runs, where each total covers the full $200$-step run including
the periodic validation and checkpointing shared identically by all
methods. \method{} lengthens the total training time by $22.0\%$ on
Qwen2.5-VL-7B and by $18.2\%$ on Qwen3-VL-8B. The overhead remains at
this level because the paired-view token log-probabilities of a
rollout batch are obtained in one forward pass, cached, and reused
across all mini-batch steps. Peak allocated memory rises by four to six
gigabytes, reflecting the cached paired-view log-probabilities and the
activations of the extra forward pass. The larger wall-clock and memory
footprint of PAPO on Qwen2.5-VL-7B again reflects its degenerate
episode, whose long responses slow generation and raise its peak
allocation about ten gigabytes above the median over the run. Both the
time and the memory overhead of \method{} are therefore set by a single
additional forward pass per rollout batch.

\begin{table}[t]
\centering
\small
\setlength{\tabcolsep}{1mm}
\begin{tabular}{@{}llccc@{}}
\toprule
\textbf{Model} & \textbf{Method} & \textbf{Total (h)} & \textbf{Overhead} & \textbf{Mem.\ (GB)} \\
\midrule
\multirow{3}{*}{Qwen2.5-VL-7B}
& GRPO & 8.2 & -- & 24.9 \\
& PAPO & 11.6 & $+41.6\%$ & 40.1 \\
& \method{} & 10.0 & $+22.0\%$ & 30.6 \\
\midrule
\multirow{3}{*}{Qwen3-VL-8B}
& GRPO & 15.3 & -- & 37.4 \\
& PAPO & 18.5 & $+21.2\%$ & 41.3 \\
& \method{} & 18.1 & $+18.2\%$ & 41.5 \\
\bottomrule
\end{tabular}
\caption{End-to-end wall-clock training time and peak per-GPU allocated
memory of the $200$-step runs on eight L20 GPUs, including the periodic
validation and checkpointing shared by all methods. The PAPO totals on
Qwen2.5-VL-7B are inflated by its degenerate episode
(Section~\ref{app:dynamics}).}
\label{tab:wallclock}
\end{table}

\section{Qualitative Case Studies}
\label{app:cases}

This section presents a qualitative analysis of three representative
items, drawn from three of the external benchmarks of
Section~\ref{app:external}. For each item we place the response of the
base model, of the GRPO baseline, and of \method{} on the same input
side by side. All three items are held-out items of benchmarks that no
arm was trained on, so the boxes illustrate the cross-distribution
transfer reported in Table~\ref{tab:general-full}. The responses are
reproduced from the generations of the Qwen2.5-VL-7B runs and are
abridged where marked with an ellipsis. Steps that determine the
outcome are followed by an annotation in italics.

\begin{figure*}[t]
\centering
\begin{casebox}{Case 2\quad Sector decomposition \ (We-Math, \texttt{test\_889})}
\footnotesize
\begin{minipage}[c]{0.40\textwidth}
\centering
\includegraphics[width=\linewidth]{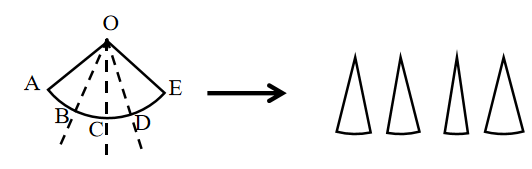}
\end{minipage}\hfill
\begin{minipage}[c]{0.56\textwidth}
\textbf{Question.}\enspace A sector-shaped cake of radius $5$\,cm is cut
into four parts along $OB$, $OC$, and $OD$. The additional edge length
compared with the original perimeter equals $2OB+2OC+2OD$. Compute its
length in cm.

\smallskip
\textbf{Options.}\enspace (A)~$5$\quad (B)~$10$\quad (C)~$20$\quad
(D)~$30$\quad (E)~No correct answer

\smallskip
\textbf{Verified answer.}\enspace (D)~$30$
\end{minipage}

\medskip
\textbf{Qwen2.5-VL-7B.}\enspace \texttt{<think>} The additional edge
length is the sum of the arc length and the radii of the original
sector \cnote{the question states the expression to be evaluated, and
the arc does not enter it}. Computing the arc length as a fraction of
the full circumference $\ldots$ it is unclear which radii contribute.
\texttt{</think>}\enspace The correct answer is: \fbox{E}\enspace
(\emph{incorrect})

\smallskip
\textbf{$+$\,GRPO.}\enspace \texttt{<think>} The sector is cut into four
equal triangles with right angles at the base \cnote{the figure places
$B$, $C$, and $D$ on the arc, and draws no right angle}, so $OB$, $OC$,
and $OD$ are legs and the Pythagorean theorem applies against a
hypotenuse of length $5$ $\ldots$ \texttt{</think>}\enspace The correct
answer is: \fbox{C}\enspace (\emph{incorrect})

\smallskip
\textbf{$+$\,\method{}.}\enspace \texttt{<think>} The figure shows that
$OA$, $OB$, $OC$, and $OD$ are all radii of the sector, so each has
length $5$\,cm. The additional edge length is therefore
$2OB+2OC+2OD = 2\cdot 5 + 2\cdot 5 + 2\cdot 5 = 30$\,cm.
\texttt{</think>}\enspace The correct answer is: \fbox{D}\enspace
(\emph{correct})

\medskip
\emph{Analysis.}\enspace The item is fixed by a single property of the
figure. The three cut lines terminate on the arc, so each has the
length of the radius and the given expression evaluates without further
geometry. Both baselines apply a template that the figure does not
support, an arc-length computation in one case and a decomposition into
right triangles in the other, and neither states what the three
segments are.
\end{casebox}
\caption{Case 2. The answer follows from one property of the figure,
that the cut lines are radii. Both baselines substitute a template for
that reading.}
\label{fig:case-cake}
\end{figure*}

\begin{figure*}[t]
\centering
\begin{casebox}{Case 3\quad Visual enumeration \ (SuperCLEVR Counting, \texttt{test\_191})}
\footnotesize
\begin{minipage}[c]{0.30\textwidth}
\centering
\includegraphics[width=\linewidth]{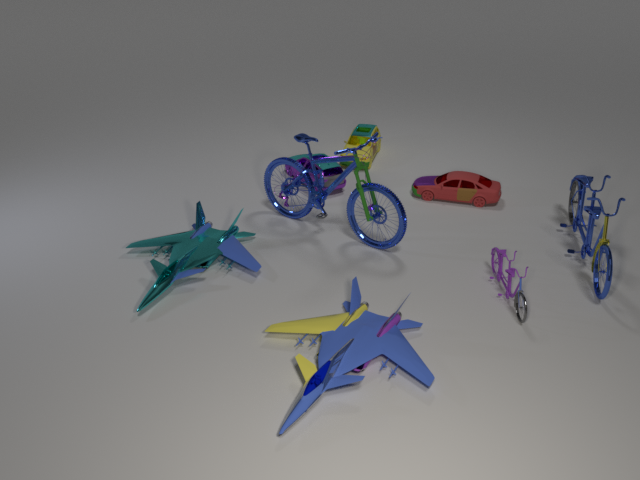}
\end{minipage}\hfill
\begin{minipage}[c]{0.66\textwidth}
\textbf{Question.}\enspace How many different items are there in the
image?

\smallskip
\textbf{Verified answer.}\enspace $8$
\end{minipage}

\medskip
\textbf{Qwen2.5-VL-7B.}\enspace \texttt{<think>} Airplanes: two
airplanes, one blue and one cyan. Bicycles: two bicycles, one blue and
one purple. Cars: three cars, yellow, blue, and red. Total
$=2+2+3=7$. \cnote{the arithmetic is correct over a list that omits one
bicycle} \texttt{</think>}\enspace The correct answer is:
\fbox{7}\enspace (\emph{incorrect})

\smallskip
\textbf{$+$\,GRPO.}\enspace \texttt{<think>} $1$.~teal fighter jet.
$2$.~blue and white fighter jet. $3$.~blue bicycle. $4$.~purple
bicycle. $5$.~red car. $6$.~yellow car. $7$.~purple car. Counting these
unique objects, I find a total of $7$ different items. \cnote{the list
stops one object short of the scene} \texttt{</think>}\enspace The
correct answer is: \fbox{7}\enspace (\emph{incorrect})

\smallskip
\textbf{$+$\,\method{}.}\enspace \texttt{<think>} Let us count the
distinct items in the image: $1$.~one teal fighter jet. $2$.~one blue
fighter jet. $3$.~one blue single-seater bicycle. $4$.~one purple
single-seater bicycle. $5$.~one red car. $6$.~one yellow and white car.
$7$.~one purple and blue car. $8$.~one blue tandem bicycle. So we have
$8$ distinct items. \texttt{</think>}\enspace The correct answer is:
\fbox{8}\enspace (\emph{correct})

\medskip
\emph{Analysis.}\enspace Neither baseline misreads an object that it
has enumerated, and the arithmetic each performs over its own list is
correct. The GRPO list coincides with the first seven entries of the
\method{} list, and the one item it leaves out is the blue tandem
bicycle standing behind another bicycle. An enumeration that stops
early remains internally consistent at every step, which is the
property that a scalar outcome reward cannot separate from a complete
enumeration.
\end{casebox}
\caption{Case 3. Both baselines compute correctly over an incomplete
enumeration. The item that only \method{} enumerates is the partly
occluded bicycle.}
\label{fig:case-count}
\end{figure*}

\paragraph{What the baseline responses have in common.}
The two baselines fail in two ways across the three items. In the
first, the response applies a familiar template and does not state the
property of the figure that fixes the answer. The ordering of a scale
drawing is reported in the reverse of what the panel shows
(Figure~\ref{fig:case-fish}), and the three cut lines of a sector are
treated as the legs of right triangles (Figure~\ref{fig:case-cake}). In
the second, an enumeration covers part of the scene and the computation
performed over it is internally consistent
(Figure~\ref{fig:case-count}). Both are consistent with the
formalization of Section~\ref{sec:prelim} of the main paper. An outcome-only reward
scores a single field, so a response that selects a listed option
without consulting the image receives the same score as one that
selects it after reading the image.

\paragraph{What the corrected responses have in common.}
The \method{} responses are neither longer nor more elaborate than the
baseline responses, and in the two items that require computation they
invoke the same arithmetic. What separates them is that each states a
property of the presented image before computing: which of the four
species is the smallest at the common scale, that the cut lines
terminate on the arc and are therefore radii, and that a second blue
bicycle stands behind the first. This is the behavior that the
mixed-view distribution is designed to favor, since a response whose
answer does not depend on the presented view cannot be correct on both
views of a pair.

\begin{figure*}[t]
\centering
\begin{casebox}{Case 1\quad Visual size comparison \ (MathVista, \texttt{test\_835})}
\footnotesize
\begin{minipage}[c]{0.30\textwidth}
\centering
\includegraphics[width=\linewidth]{figs/cases/case01_fish_smallest.png}
\end{minipage}\hfill
\begin{minipage}[c]{0.66\textwidth}
\textbf{Question.}\enspace What is the smallest species shown? Please
select the correct option from \texttt{[chinlea, arganodus, semionotus,
xenacanthus]}.

\smallskip
\textbf{Verified answer.}\enspace \texttt{semionotus}
\end{minipage}

\medskip
\textbf{Qwen2.5-VL-7B.}\enspace \texttt{<think>} The scale bar at the
bottom indicates that $50$\,cm is used to represent the length of the
fish. ``Xenacanthus'' appears to be the longest, extending beyond the
$100$\,cm mark \cnote{Arganodus, not Xenacanthus, is the longest fish
in the panel}, ``Semionotus'' is around $50$\,cm, ``Chinlea'' is
shorter than ``Semionotus'' but close to $50$\,cm, and ``Arganodus'' is
the shortest, clearly shorter than $50$\,cm \cnote{Arganodus spans
about twice the scale bar, so the stated ordering reverses the
drawing}. \texttt{</think>}\enspace The correct answer is:
\fbox{arganodus}\enspace (\emph{incorrect})

\smallskip
\textbf{$+$\,GRPO.}\enspace \texttt{<think>} ``Xenacanthus'' appears to
be the longest, ``Arganodus'' is the second longest, ``Chinlea'' is a
shorter fish with prominent fins and appears to be smaller than both
``Xenacanthus'' and ``Arganodus'', and ``Semionotus'' seems to be the
shortest with a compact body. Comparing these, ``Chinlea'' is visually
smaller \cnote{this contradicts the preceding sentence, which names
Semionotus as the shortest}. \texttt{</think>}\enspace The correct
answer is: \fbox{chinlea}\enspace (\emph{incorrect})

\smallskip
\textbf{$+$\,\method{}.}\enspace \texttt{<think>} The image shows a
scale drawing of prehistoric fish alongside a human silhouette to
provide a size comparison. The species names are labeled above the
corresponding images. The smallest fish depicted is ``Semionotus'',
which is notably smaller than both ``Xenacanthus'' and ``Arganodus''.
The size difference is visually apparent, with ``Semionotus'' being
significantly shorter and thinner than the other species shown.
\texttt{</think>}\enspace The correct answer is:
\fbox{semionotus}\enspace (\emph{correct})

\medskip
\emph{Analysis.}\enspace The four species are drawn to a common scale
against a $50$\,cm bar, so the ordering can be read from the panel
alone. The base model reports the reverse ordering and names the
largest of the four as the shortest. The GRPO response states the
correct extremum, that ``Semionotus'' seems to be the shortest, and
selects a different species in the next sentence. Only the final field
is scored, so the objective does not tie the selection to the
description that precedes it.
\end{casebox}
\caption{Case 1. Both baselines report a size ordering that the scale
drawing does not support, and the GRPO response contradicts its own
description at the selection step.}
\label{fig:case-fish}
\end{figure*}

\section{Limitations}
\label{app:limitations}

We identify three aspects of this work that bound its current scope
and point to future directions.

The strategy of synthesizing verified counterfactual pairs through
object-centric interventions does not yet cover every domain in which
vision--prior conflicts arise. For
instance, faithful interventions are substantially harder to
construct for charts, documents, or mathematical diagrams, where the
answer-changing edit is structural rather than object-level. We hope
the underlying principle, an intervention coupled with a verified
answer change, serves as a foundation for extending paired
supervision to these domains or for mining naturally occurring pairs.

\method{} acts on the decision a model forms from a visual difference
it has already encoded. The mixed-view distribution creates a reward
margin for visual reliance at the data level for any backbone, but a
model whose representation does not separate the two views cannot
realize that margin, and the cross-view divergence then has little to
act on. What the framework improves is the use a model makes of the
evidence it encodes rather than the fidelity with which it encodes it,
although end-to-end training may also adapt the visual encoder.

Finally, \method{} introduces additional computational cost, as the
cross-view divergence requires one extra forward pass on the paired
view per rollout batch, whose token log-probabilities are then cached
and reused across the mini-batch steps of the update
(Section~\ref{app:cost}), and our experiments cover backbones up to 8B
parameters. Future work will focus on optimizing this overhead and on
validating the approach at larger scales.

\section{LLM Usage Statement}
\label{app:llm}

A large language model (LLM) assisted the preparation of this
manuscript in a restricted capacity, checking grammar and spelling
and suggesting alternative phrasings for sentences drafted by the
authors. No research idea, analysis, or substantive passage of the
paper originates from an LLM, and the authors take full
responsibility for the final text.

Separately, as documented in the main paper and
Section~\ref{app:pipeline}, large language models and image-generation
models serve as components of the \bench{} construction pipeline itself.
Their outputs constitute the studied dataset and are part of the paper's
experimental methodology, rather than a writing aid, and every released
item is adjudicated against the acceptance criteria described in
Section~\ref{app:pipeline}.

\end{document}